\documentclass{article} 
\usepackage{iclr2027_conference,times}

\usepackage{amsmath,amsfonts,bm}

\def\eqref#1{equation~\ref{#1}}

\def\1{\bm{1}}

\DeclareMathAlphabet{\mathsfit}{\encodingdefault}{\sfdefault}{m}{sl}
\SetMathAlphabet{\mathsfit}{bold}{\encodingdefault}{\sfdefault}{bx}{n}

\usepackage{hyperref}
\usepackage{url}
\usepackage{multirow}
\usepackage{booktabs}
\usepackage{amssymb}
\usepackage{tabularx, array}
\usepackage{colortbl}
\usepackage{makecell}
\usepackage{graphicx}
\usepackage{placeins}
\usepackage{array}
\usepackage{comment}
\usepackage{arydshln}
\usepackage{enumitem}
\usepackage{algorithm}
\usepackage{natbib}
\usepackage{algpseudocode}
\definecolor{lightgraybg}{gray}{0.92}
\definecolor{resourcelinkblue}{HTML}{2056A0}
\usepackage[most]{tcolorbox}

\newcommand{\algstage}[1]{%
	\Statex \colorbox{blue!7}{%
		\parbox{\dimexpr\linewidth-2\fboxsep\relax}{%
			\footnotesize\color{gray!70!black}\textit{\# #1}}}}

\newtcolorbox{promptbox}[1]{
	enhanced,
	breakable,
	colback=gray!6,
	colframe=gray!65,
	boxrule=0.8pt,
	arc=2mm,
	left=2.5mm,
	right=2.5mm,
	top=2mm,
	bottom=2mm,
	title=\textbf{#1},
	colbacktitle=gray!65,
	coltitle=white,
	fonttitle=\small\bfseries,
	fontupper=\small
}

\tcbuselibrary{listings}
\usepackage{textcomp}
\definecolor{CaseNeutral}{HTML}{59636E}
\definecolor{CaseBlue}{HTML}{3F647E}
\definecolor{CaseGreen}{HTML}{39745B}
\definecolor{CaseRed}{HTML}{975454}
\tcbset{case record/.style={
	enhanced, breakable,
	colback=gray!3, colframe=#1, colbacktitle=#1, coltitle=white,
	boxrule=0.65pt, arc=2mm,
	left=2.5mm, right=2.5mm, top=2mm, bottom=2mm,
	fonttitle=\fontencoding{T1}\fontfamily{ptm}\selectfont\small\bfseries,
	fontupper=\fontencoding{T1}\fontfamily{ptm}\selectfont\small,
	before skip=6pt, after skip=6pt,
	pad at break*=1.5mm, lines before break=4
}}
\newtcolorbox{casestudybox}[2]{case record=#1,
	title={#2}, title after break={#2\enspace (continued)}}
\newcommand{\caseheading}[2]{%
	\par\addvspace{9pt}\noindent{\color{#1}\bfseries #2}\par\nobreak\smallskip\nobreak}
\lstdefinestyle{case transcript}{language={},basicstyle=\fontencoding{T1}\fontfamily{ptm}\selectfont\small,
		columns=fullflexible,keepspaces=true,showstringspaces=false,
		breaklines=true,breakatwhitespace=false,breakautoindent=false,
		breakindent=1em,tabsize=2,upquote=true,
		aboveskip=0pt,belowskip=0pt,mathescape=true}
\newcommand{\casefile}[3]{%
	\par\addvspace{9pt}\noindent\begin{minipage}{\linewidth}
	\caseheading{#1}{#2}%
	\lstinputlisting[style=case transcript,lastline=4]{#3}%
	\end{minipage}\par\nobreak
	\lstinputlisting[style=case transcript,firstline=5]{#3}}
\newcommand{\casefullfile}[3]{%
	\par\addvspace{9pt}\noindent\begin{minipage}{\linewidth}
	\caseheading{#1}{#2}%
	\lstinputlisting[style=case transcript]{#3}%
	\end{minipage}\par}

\title{Skill-$\pi$: Skill-Policy Co-Evolution for Self-Improving Multimodal Reasoning}

\author{Pingyi Miao$^{1}$ \quad Xianlai Chen$^{1}$ \quad Yunbo Wang$^{1}$ \quad Yuxin Peng$^{2}$ \\
$^{1}$Central South University \quad $^{2}$Peking University \\[0.5ex]
\multicolumn{1}{@{}c@{}}{\makebox[\textwidth][c]{{\normalfont\normalsize\hypersetup{hidelinks}%
\href{https://miaopingyi.github.io/Skill-pi/}{\raisebox{-0.15ex}{\includegraphics[height=1em]{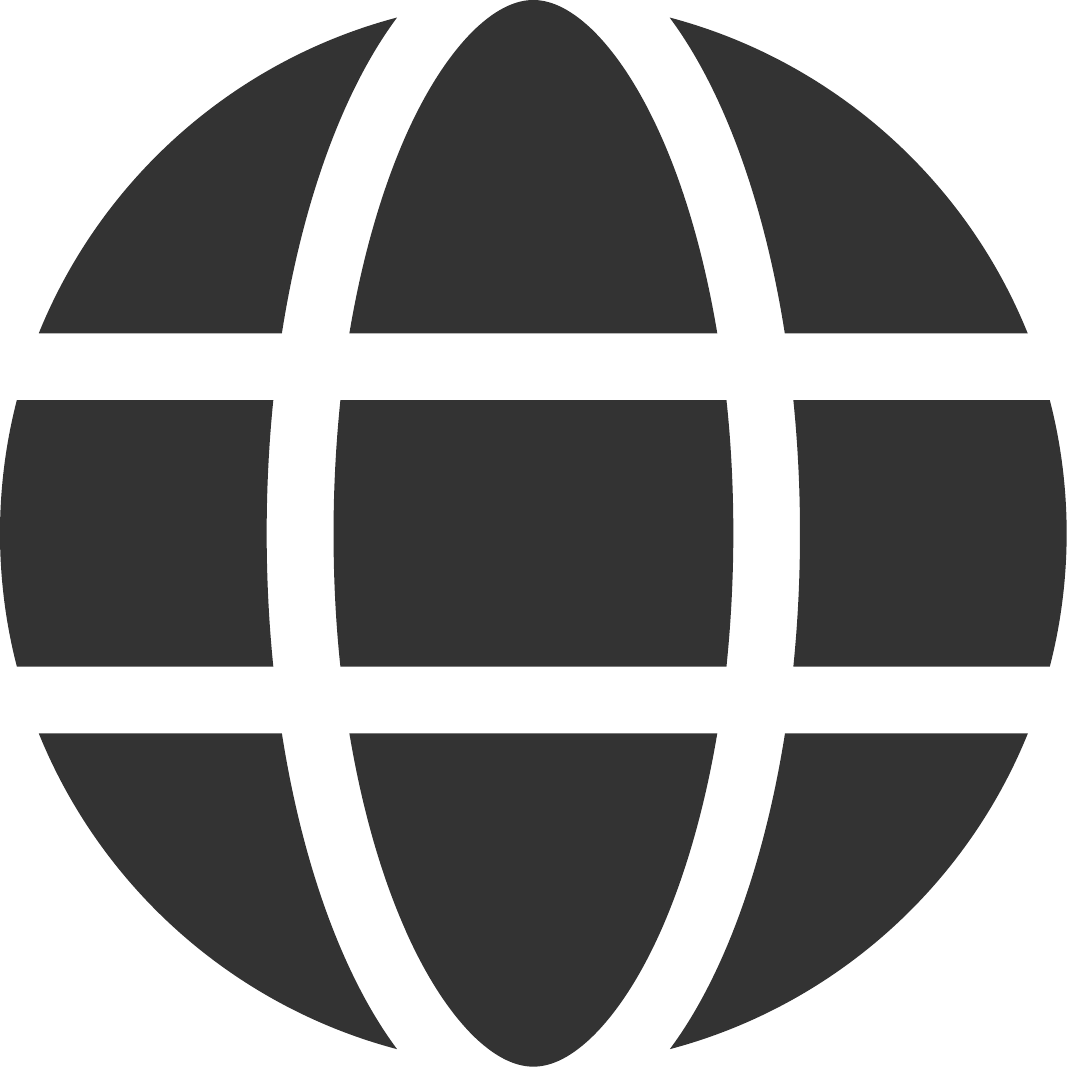}}\hspace{0.4em}\textcolor{resourcelinkblue}{Project page}}%
\hspace{1em}\textcolor{gray!45}{\textbar}\hspace{1em}%
\href{https://github.com/Miaopingyi/Skill-Pi}{\raisebox{-0.15ex}{\includegraphics[height=1em]{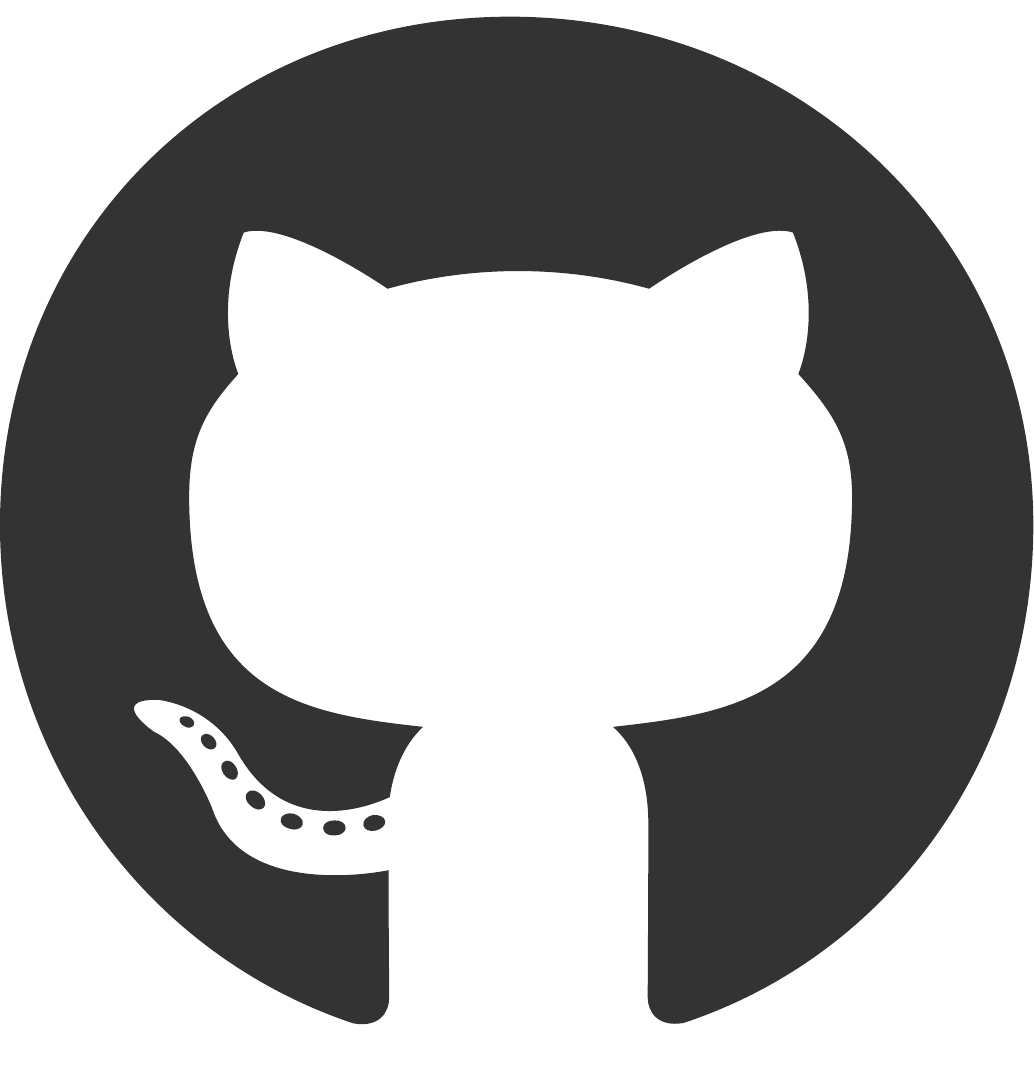}}\hspace{0.4em}\textcolor{resourcelinkblue}{GitHub}}%
\hspace{1em}\textcolor{gray!45}{\textbar}\hspace{1em}%
\href{https://huggingface.co/target4860/Skill-Pi}{\raisebox{-0.15ex}{\includegraphics[height=1em]{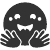}}\hspace{0.4em}\textcolor{resourcelinkblue}{Hugging Face}}}}}}

\iclrfinalcopy
\begin{document}

\maketitle

\begin{abstract}
	Post-training with explicit reasoning trajectories is important for enhancing the reasoning capabilities of Multimodal Large Language Models (MLLMs).
	However, obtaining high-quality reasoning trajectories typically requires costly human annotation or supervision from stronger external models.
	To reduce this cost, self-improvement paradigms have emerged, enabling models to generate, verify, and learn from their own reasoning experience.
	Despite their effectiveness, existing self-improvement methods remain largely trajectory-centric, repeatedly consuming sample-specific reasoning trajectories while leaving persistently unresolved samples with little contribution to subsequent improvement.
	In this work, we introduce Skill-$\pi$, \textit{a \textbf{skill}-\textbf{p}ol\textbf{i}cy co-evolution framework that turns self-generated multimodal experience into reusable reasoning skills and continuously expands their capability coverage.}
	In Skill-$\pi$, a shared MLLM policy jointly performs skill selection, utilization, and evolution, with stage-specific credit assignment yielding learning signals according to the downstream consequences of each decision.
	The newly-recovered successful experience further improves the parametric policy and evolves the skill library, allowing reusable skills and the policy to improve iteratively across evolution rounds.
	Experiments show that Skill-$\pi$ achieves up to $3\times$ higher evolutionary efficiency and $2.7\times$ greater data efficiency than existing self-improvement methods.
	Across diverse benchmarks spanning mathematical, chart/document, and general multimodal reasoning, Skill-$\pi$ also achieves stronger performance against representative multimodal reasoning models.
\end{abstract}

\section{Introduction}
Multimodal Large Language Models (MLLMs) have demonstrated rapidly growing capabilities in visual understanding~\citep{understanding1,understanding2,understanding3} and multimodal reasoning~\citep{reasoning1,reasoning2,reasoning3}.
Beyond scaling model capacity and pre-training data, post-training with explicit reasoning trajectories has become an important approach for eliciting complex reasoning behaviors~\citep{post1,post2,post3}.
However, obtaining high-quality reasoning supervision typically necessitates human-authored rationales or stronger external models~\citep{distillation1}, thereby making such supervision costly to scale~\citep{cost1,cost2}.
Recent self-improvement methods provide a promising alternative which enables models to generate, verify, and learn from their own reasoning experience~\citep{star,r3v,rest}.
By repeatedly translating turning verified trajectories into supervision for iterative fine-tuning~\citep{rft,vista} or reinforcement learning~\citep{evolmm,agent0vl,mmzero}, these methods establish a scalable pathway toward continuous self-improvement.
Despite their effectiveness, existing methods remain predominantly trajectory-centric, repeatedly generating and consuming sample-specific reasoning traces across successive rounds of training.
This raises a fundamental question in iterative self-improvement: \textit{what knowledge from  model's own experience should persist across rounds of evolution?}

\begin{figure}[!t]
	\centering
	\includegraphics[width=\textwidth]{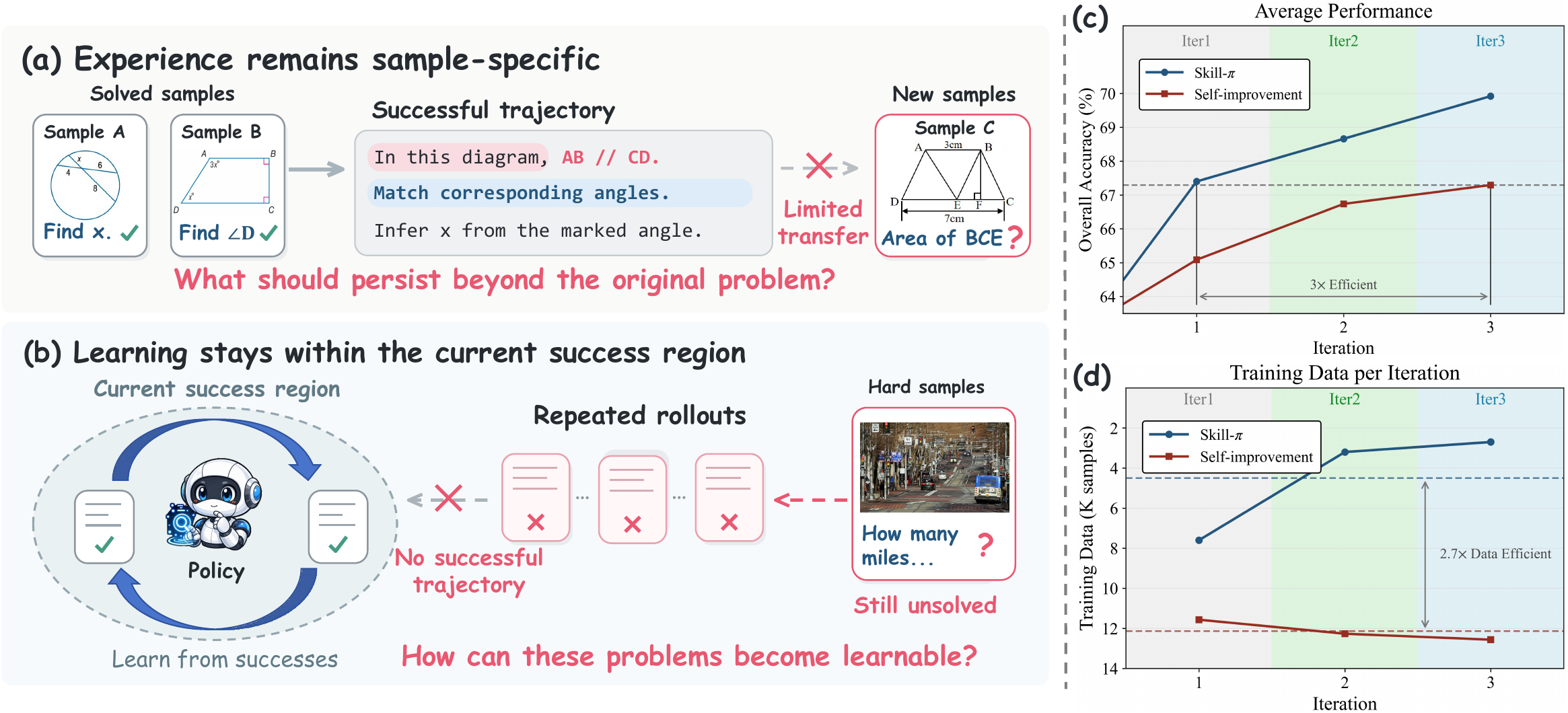}
	\vspace{-10pt}
	\caption{\textbf{Limitations of trajectory-centric self-improvement and the advantages of Skill-$\pi$.}
		(a) Reasoning trajectories remain tied to individual samples, limiting experience transfer.
		(b) Learning from successful trajectories confines improvement to the policy's current success region.
		(c) Skill-$\pi$ achieves up to $3\times$ higher evolutionary efficiency than existing self-improvement methods.
		(d) Skill-$\pi$ achieves $2.7\times$ higher data efficiency.}
	\label{fig:problem} 
	\vspace{-10pt}
\end{figure}

Previous studies have explored the collection and selection of trajectories from successful attempts~\citep{star,rest,rft}, the rationalization and refinement of failed trials~\citep{star,r3v}, or partial reuse of trajectories for subsequent resampling~\citep{vista}. 
Nevertheless, two fundamental limitations remain.
(1) Reasoning trajectories are an overly instance-specific carrier of persistent experience. As shown in Fig.~\ref{fig:problem}(a), sample-specific visual content and solution paths obscure the reusable reasoning patterns within trajectories, making them difficult to accumulate and transfer across samples and evolution rounds.
(2) Trajectory-centric self-improvement remains largely confined to the model's current success region shown in Fig.~\ref{fig:problem} (b). Policy updates are primarily driven by trajectories that the model can already solve or locally recover, whereas persistently failing samples yield little actionable signal for directing subsequent exploration. 
Consequently, the model becomes increasingly proficient within its existing capability coverage without systematically expanding beyond it.
This reveals a different view of self-improvement: successful experiences reveal capabilities to retain and reuse, while persistent failures expose where the model's capability coverage should expand.

Motivated by this perspective, we propose Skill-$\pi$, a skill-policy co-evolution framework for self-improving multimodal reasoning.
Skill-$\pi$ preserves self-generated experience at two complementary levels: successful trajectories are internalized into the parametric policy, while recurring reasoning behaviors across related successes are abstracted into a persistent library of transferable skills.
These skills persist across rounds to guide subsequent exploration, while the newly-generated success experience further improves the policy and refines the skill library, forming a reciprocal cycle of skill and policy evolution.
To optimize this co-evolutionary process, Skill-$\pi$ trains a shared MLLM policy for skill selection, utilization, and evolution using GRPO~\citep{deepseekmath}.
Instead of supervising each stage independently, we assign stage-specific credit based on interaction outcomes, and jointly optimize skill decisions and policy learning via the consequences of generated experiences.
Figs.~\ref{fig:problem}(c) and (d) preview the resulting efficiency gains: Skill-$\pi$ matches the three-iteration performance of previous self-improvement baselines in just one iteration, while these baselines consume $2.7\times$ more self-generated training data per iteration on average.
In summary, our main contributions are as follows:
\begin{itemize}
	\item We show that recurring successful behaviors in self-generated experience can be abstracted into transferable skills that persist across rounds and guide subsequent exploration. With this finding, we propose Skill-$\pi$, a skill-policy co-evolution framework that jointly accumulates experience in skill library and parametric policy.
	
	\item We introduce stage-specific credit assignment for co-evolving skills and policy. A shared MLLM policy performs skill selection, utilization, and evolution, with each stage being optimized according to its corresponding downstream interaction outcomes.
	
	\item Extensive experiments demonstrate that Skill-$\pi$ achieves stronger multimodal reasoning performance, with up to $3\times$ higher evolutionary efficiency and $2.7\times$ greater data efficiency than existing self-improvement methods.
\end{itemize}

\section{Related Work}

\subsection{Post-training for Multimodal Reasoning}

Multimodal reasoning is strengthened through supervised fine-tuning on synthesized reasoning trajectories~\citep{llavacot,mulberry,mammoth} and reinforcement learning with verifiable rewards~\citep{visionr1,mmeureka,vlaathinker}.
Cross-modal formalization transfers textual reasoning supervision to visual tasks~\citep{r1onevision}, while reasoning-oriented initialization and reward-driven optimization develop longer reasoning processes~\citep{visionr1,openvlthinker}. 
Step-wise rewards further shape intermediate reasoning~\citep{r1vl}.
These approaches improve the supervision and optimization of reasoning behavior.
Skill-$\pi$ complements them with persistent skill memory that makes strategies distilled from prior experience explicitly available during the generation of new training trajectories.

\subsection{Self-Improvement for Multimodal Reasoning}

Self-improvement bootstraps reasoning by repeatedly sampling, filtering, and learning from model-generated solutions~\citep{star,rft,rest,mstar}.
Beyond retaining successful attempts, answer-conditioned rationalization and reflection recover unsuccessful solutions~\citep{star,r3v,rerest}, while visual-attention-based selection and prefix reuse improve subsequent exploration~\citep{vista}.
Difficulty-aware data allocation, guided sampling, and head-tail rebalancing address the uneven coverage of hard problems in self-generated supervision~\citep{dartmath,socratic,headtail}.
Together, these studies show that self-improvement depends on both trajectory quality and which problems contributing training experience.
Skill-$\pi$ addresses this challenge through cross-instance strategy transfer, where it consolidates related successes into reusable skills and uses them to steer exploration on problems that remain unsolved in repeated sampling.

\subsection{Skill-Based Experience Reuse}

Persistent experience stores empower agents to reuse executable procedures and natural-language insights across tasks~\citep{voyager,expel,agentevolver,agentpro}.
Recent work brings skill reuse into training by coupling library evolution with policy optimization and learning how to select, apply, and distill skills~\citep{skillrl,skill1,skillclaw,skillrevise}.
Skills also serve as a training-time interface for task synthesis and verification, allowing the curriculum to co-evolve with the library~\citep{skillsp,evoskill,skillos,co}.
SkillRL~\citep{skillrl} couples similarity-based skill retrieval with trajectory-level RL, while Skill1~\citep{skill1} learns reranking from historical utility and credits distillation through current-task returns relative to that utility.
Skill-$\pi$ develops visually grounded skills by consolidating reasoning patterns across successful instances and uses visual-state compatibility to guide their transfer to unresolved queries.
Its stage-specific credit compares alternative skill branches on the current query for selection, evaluates reasoning outcomes within each branch for utilization, and uses subsequent reuse outcomes to credit skill evolution.

\begin{figure}[htbp]
	\centering
	\includegraphics[width=\textwidth]{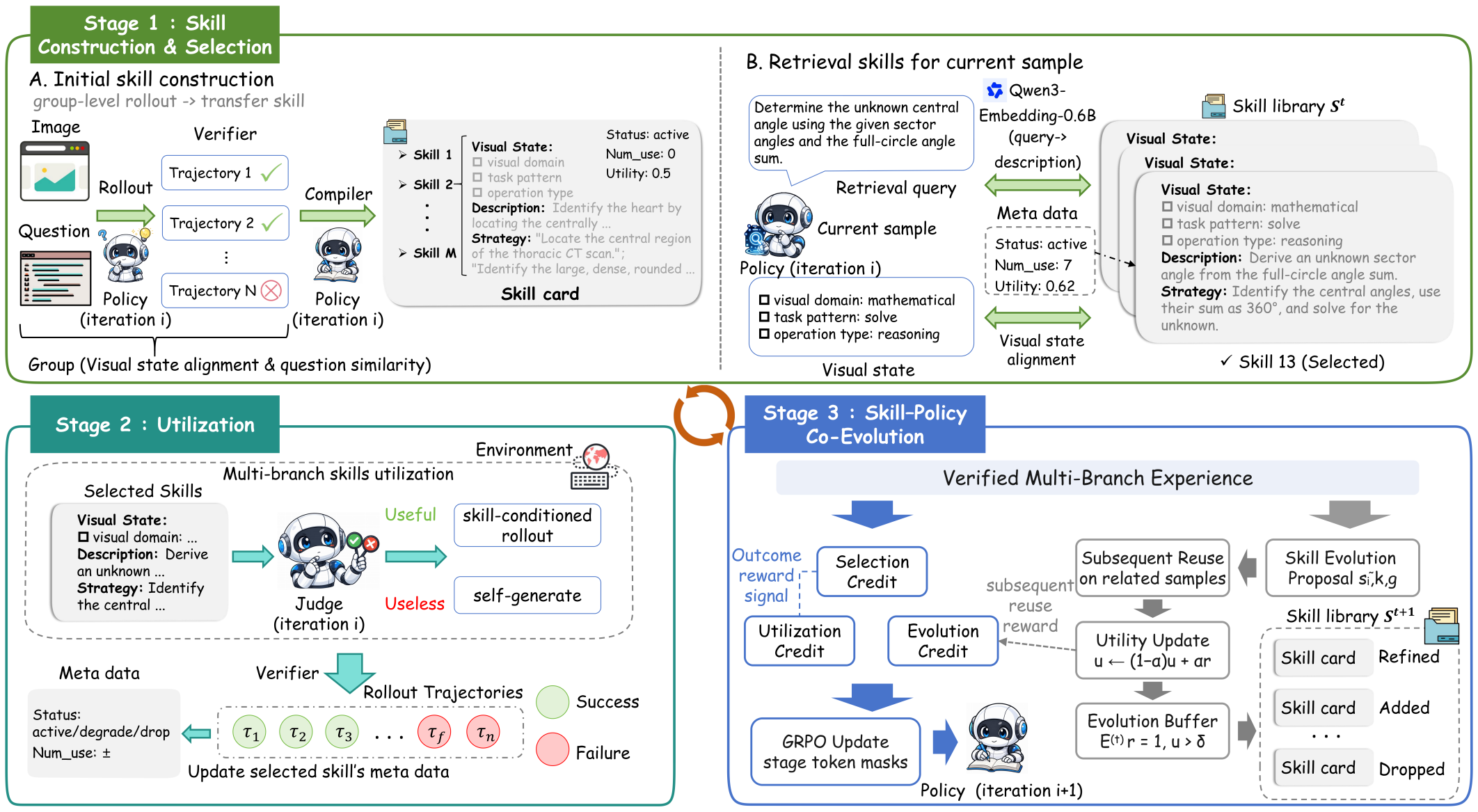}
	\caption{\textbf{Overview of Skill-$\pi$}. Skill-$\pi$ constructs reusable skills from cross-sample experience, uses them to guide multi-branch reasoning, and applies stage-specific credit to skill selection, utilization, and evolution. The policy and skill library are iteratively updated through skill-policy co-evolution.}
	\label{fig:overview} %
\end{figure}

\section{Method}

We present Skill-$\pi$, a skill-policy co-evolution framework that augments a MLLM policy with a persistent library of reusable reasoning skills, as illustrated in Fig.~\ref{fig:overview}.
At each evolution round, the current skill library guides the policy to generate new reasoning experience, while successful experience is subsequently used to update both the parametric policy and the skill library.
A shared MLLM conducts the learnable behaviors involved in this process, including skill selection, utilization, and evolution.
We first introduce the problem setup and skill representation in Sec.~\ref{method:preliminary}, then describe how Skill-$\pi$ constructs and reuses skills for experience generation in Sec.~\ref{method:skillpi}, and finally present the stage-specific optimization and iterative skill-policy co-evolution in Sec.~\ref{method:evolution}.

\subsection{Preliminaries}
\label{method:preliminary}

Given a multimodal training set $\mathcal{D}=\{(I_i,q_i,a_i)\}_{i=1}^{N}$, Skill-$\pi$ optimizes a MLLM policy $\pi_{\theta}^{(t)}$ and a persistent skill library $\mathcal{S}^{(t)}=\{s_j^{(t)}\}_{j=1}^{M_t}$ at evolution round $t$. Each skill is represented as $s_j=(v_j,\delta_j,\rho_j,u_j)$, where $v_j=(\mathrm{domain}_j,\mathrm{pattern}_j,\mathrm{operation}_j)$ characterizes the visual state under which the skill is applicable. The skill description $\delta_j$ specifies its reusable reasoning behavior and applicability, $\rho_j$ describes the corresponding reasoning strategy, and $u_j$ records its empirical utility from previous interactions. 
We initialize the skill library from verified successful experience $\mathcal{T}^{(0)}$, which is abstracted across related samples to construct initial skill library $\mathcal{S}^{(0)}$.

\subsection{Skill-$\pi$ Workflow}
\label{method:skillpi}
Skill-$\pi$ accumulates reusable reasoning strategies from successful experience and transfers them to unresolved samples in subsequent exploration.
Starting from the successful trajectory in Sec.~\ref{method:preliminary}, we construct a skill library through cross-sample abstraction and use it to guide policy interaction.

\paragraph{Skill Construction.}
For each successful sample, we derive a visual state $v_i=(\mathrm{domain}_i,\mathrm{pattern}_i,\mathrm{operation}_i)$ from its image and question. Samples with the same visual state are grouped according to question-embedding similarity. For each group $\mathcal{G}_j$, recurring reasoning behaviors across successful trajectories are distilled into a skill description $\delta_j$ and a transferable reasoning strategy $\rho_j$, forming $s_j=(v_j,\delta_j,\rho_j,u_0)$, where $u_0$ is the initial empirical utility. This cross-sample abstraction reduces sample-specific solution leakage and preserves reasoning strategies that recur across related problems. The resulting skills form the initial library $\mathcal{S}^{(0)}=\{s_j\}_{j=1}^{M_0}$.

\paragraph{Skill Selection.}
Given a training sample \(x_i=(I_i,q_i)\) with visual state \(v_i\), we first filter the current skill library by visual-state compatibility. Specifically, skills satisfying \(v_j=v_i\) form the candidate set \(\mathcal{C}_i^{(t)}=\{s_j\in\mathcal{S}^{(t)}\mid v_j=v_i\}\). The shared policy then generates a skill-oriented retrieval query \(z_i\), which is used to retrieve relevant skill descriptions:
\begin{equation}
	\mathcal{B}_{i}^{(t)}
	=
	\operatorname{Top}_{L,s_j\in\mathcal{C}_i^{(t)}}
	\operatorname{Sim}
	\left(
	E(z_i),
	E(\delta_j)
	\right),
\end{equation}
where $E(\cdot)$ denotes a frozen text encoder and $L$ is the retrieval budget, distinct from the number $K$ of selection decisions. Conditioned on the same retrieved candidate set $\mathcal{B}_{i}^{(t)}$, the policy selects distinct skills $\{s_{i,k}^{*}\}_{k=1}^{K}$. Each selected skill defines a distinct utilization branch, allowing alternative skill choices to be evaluated under a shared retrieval context.
For samples that remain unresolved under unguided policy sampling, this retrieval process transfers strategies distilled from related successful samples to guide further exploration.

\paragraph{Skill Utilization.}
Each selected skill $s_{i,k}^{*}$ defines a skill-conditioned reasoning branch. Rather than generating a single trajectory for each selection, the policy sampling $G$ reasoning trajectories $\{\tau_{i,k,g}\}_{g=1}^{G}$ derived from $\pi_{\theta}^{(t)}(\cdot \mid x_i,s_{i,k}^{*})$ under the same selected skill. The skill description $\delta_{i,k}^{*}$ and strategy $\rho_{i,k}^{*}$ are provided as optional guidance, while the policy may ignore guidance that conflicts with the visual evidence. Each trajectory is evaluated by the task verifier as $r_{i,k,g}=\mathcal{V}(\operatorname{Ans}(\tau_{i,k,g}),a_i)$. This associates each skill-selection decision with multiple downstream reasoning outcomes, which are later used to derive stage-aligned credit for skill selection and utilization.
When skill-guided utilization succeeds on a previously unresolved sample, the resulting trajectory becomes new verified experience for subsequent policy and skill evolution.

\paragraph{Skill Evolution Proposal.}
After completing all K$\times$G utilization rollouts, the shared policy generates one task-level proposal $\tilde s_i$ from $\mathcal O_i=\{(s_{i,k}^*,\tau_{i,k,g},r_{i,k,g})\}_{k,g}$, which collects the selected skill, reasoning trajectory, and task reward for every skill branch and rollout. This proposal compares skill choices, successful strategies, and remaining failures to summarize reusable experience. Proposals from related tasks accumulate until they satisfy the unique-sample support and consistency requirements of skill construction. They are then jointly abstracted into a skill through the same construction procedure, with provenance links retained for subsequent credit assignment.

\subsection{Skill-Policy Co-Evolution}
\label{method:evolution}

Skill-$\pi$ iteratively co-evolves the policy and skill library through self-generated experience.
At evolution round $t$, the current library $\mathcal{S}^{(t)}$ guides the policy $\pi_{\theta}^{(t)}$ through skill selection, utilization, and evolution.
The resulting task outcomes provide stage-specific learning signals for policy optimization, while successful proposals are consolidated to update the library from $\mathcal{S}^{(t)}$ to $\mathcal{S}^{(t+1)}$.

\subsubsection{Stage-Specific Credit Assignment.}
The multi-stage rollout structure induces different comparison groups for different policy decisions. For skill utilization, the selected skill $s_{i,k}^{*}$ is fixed, and the reasoning trajectories $\{\tau_{i,k,g}\}_{g=1}^{G}$ are compared within the same skill-conditioned context, isolating variation in executing skills. For skill selection, each selected skill defines a branch whose downstream value is aggregated over its utilization rollouts, and the resulting $K$ branch-level outcomes are compared to assign credit to the selection decisions. This decomposition separates credit for \emph{which skill to use} from credit for \emph{how well the selected skill is utilized}.

\paragraph{Skill Selection Credit.}
The quality of a skill-selection decision is measured by the downstream performance of the corresponding utilization branch. For each selected skill $s_{i,k}^{*}$, we first aggregate its $G$ task rewards as $\bar{r}_{i,k}=\frac{1}{G}\sum_{g=1}^{G}r_{i,k,g}$, and then compare the resulting branch-level outcomes across the $K$ selection decisions:
\begin{equation}
	A_{i,k}^{\mathrm{sel}}
	=
	\frac{\bar{r}_{i,k}-\mu_{i}^{\mathrm{sel}}}
	{\sigma_{i}^{\mathrm{sel}}+\eta},
	\qquad
	\mu_{i}^{\mathrm{sel}}
	=
	\frac{1}{K}\sum_{k=1}^{K}\bar{r}_{i,k},
	\label{eq:selection_advantage}
\end{equation}
where $\sigma_{i}^{\mathrm{sel}}$ denotes the standard deviation of $K$ branch-level rewards. This advantage assigns credit to \emph{which skill is selected} based on its expected downstream utility, while marginalizing the stochastic variation among individual utilization rollouts.

\paragraph{Skill Utilization Credit.}
For each selected skill $s_{i,k}^{*}$, we treat its $G$ utilization trajectories generated under this skill as an independent comparison group. Let $r_{i,k,g}$ denote the task reward of trajectory $\tau_{i,k,g}$. We compute the utilization advantage by normalizing rewards within the same skill-conditioned branch:
\begin{equation}
	A_{i,k,g}^{\mathrm{util}}
	=
	\frac{r_{i,k,g}-\mu_{i,k}}
	{\sigma_{i,k}+\eta},
	\qquad
	\mu_{i,k}
	=
	\frac{1}{G}\sum_{g=1}^{G}r_{i,k,g},
	\label{eq:utilization_advantage}
\end{equation}
where $\sigma_{i,k}$ denotes the corresponding reward standard deviation and $\eta>0$ is a numerical stabilizer, distinct from the GRPO clipping radius $\epsilon$. Since all trajectories in the group share the same sample $x_i$ and selected skill $s_{i,k}^{*}$, the resulting advantage attributes relative performance to variation in skill utilization rather than skill selection.

\paragraph{Skill Evolution Credit.}
A task-level proposal receives credit through the skill constructed from its group. Let $j(i)$ identify this skill and $\hat u_i=u_{j(i)}$ its utility, which is updated once per subsequent skill-query interaction by $u_j\leftarrow(1-\alpha)u_j+\alpha\bar r_j$, where $\bar r_j$ averages its $G$ rollout rewards. For an update batch $\mathcal H$ of feedback-bearing proposals from different construction groups, we compute
\begin{equation}
 A_i^{\mathrm{evo}}=\frac{\hat u_i-\mu_{\mathcal H}^{\mathrm{evo}}}{\sigma_{\mathcal H}^{\mathrm{evo}}+\eta},
 \qquad \mu_{\mathcal H}^{\mathrm{evo}}=\frac{1}{|\mathcal H|}\sum_{i\in\mathcal H}\hat u_i.
 \label{eq:evolution_advantage}
\end{equation}
Here $\sigma_{\mathcal H}^{\mathrm{evo}}$ is the corresponding standard deviation. All proposals contributing to a skill share its utility, while proposals awaiting construction or reuse feedback are excluded from this update.

\subsubsection{Joint Skill-Policy Evolution.}

\paragraph{Policy Evolution.}
The shared MLLM is optimized with the stage-specific advantages derived above. Let $\mathcal{M}^{c}$ denote the token mask corresponding to stage $c\in\{\mathrm{sel},\mathrm{util},\mathrm{evo}\}$, such that each credit signal is applied only to tokens generated at its corresponding decision stage. For a stage-specific comparison group $\mathcal{G}^{c}$, we define the masked GRPO objective as
\begin{equation}
	\mathcal{J}_{\mathrm{GRPO}}^{c}(\theta)
	=
	\mathbb{E}
	\left[
	\frac{1}{|\mathcal{G}^{c}|}
	\sum_{b\in\mathcal{G}^{c}}
	\frac{1}{|\mathcal{M}_{b}^{c}|}
	\sum_{m\in\mathcal{M}_{b}^{c}}
	\min
	\left(
	\rho_{b,m}A_b^{c},
	\operatorname{clip}
	(\rho_{b,m},1-\epsilon,1+\epsilon)A_b^{c}
	\right)
	\right],
	\label{eq:masked_grpo}
\end{equation}
where $\rho_{b,m}=\pi_{\theta}(y_{b,m}\mid h_{b,m})/\pi_{\theta_{\mathrm{old}}}(y_{b,m}\mid h_{b,m})$, and $b$ indexes decisions in the corresponding group. For proposals, the denominator uses their recorded generating policy. We obtain $\mathcal{J}_{\mathrm{sel}}$, $\mathcal{J}_{\mathrm{util}}$, and $\mathcal{J}_{\mathrm{evo}}$ by applying Eq.~\ref{eq:masked_grpo} to their respective stage-specific groups and advantages.
The overall policy objective combines the three stage-specific objectives:
\begin{equation}
	\mathcal{J}(\theta)
	=
	\mathcal{J}_{\mathrm{util}}
	+
	\lambda_{\mathrm{sel}}\mathcal{J}_{\mathrm{sel}}
	+
	\lambda_{\mathrm{evo}}\mathcal{J}_{\mathrm{evo}}
	-
	\beta
	D_{\mathrm{KL}}
	\left(
	\pi_{\theta}\Vert\pi_{\mathrm{ref}}
	\right),
	\label{eq:joint_objective}
\end{equation}
where $\lambda_{\mathrm{sel}}$ and $\lambda_{\mathrm{evo}}$ control the contributions of skill selection and skill evolution, respectively, and $\beta$ controls the KL regularization toward the reference policy.

\paragraph{Skill Library Evolution.}
Task-level proposals with successful supporting experience enter an accumulation buffer:
\begin{equation}
 \mathcal E^{(t)}=\{(x_i,\mathcal O_i,\tilde s_i)\mid\max_{k,g}r_{i,k,g}=1\}.
 \label{eq:evolution_buffer}
\end{equation}
Proposals are grouped by visual state and question similarity. Once a group contains at least $m$ unique samples and supporting a consistent strategy, the skill-construction pipeline abstracts it into a skill and incorporates it into the library. Groups below this support threshold remain buffered. Subsequent reuse updates the constructed skill's utility and supplies credit to its source proposals, enabling skill construction to precede utility-based optimization.

\begin{table}[!t]
	\centering
	\setlength{\belowcaptionskip}{5pt}
	\caption{Performance of Qwen2.5-VL models with different self-improvement methods on medical and mathematical benchmarks. SFT-Seed denotes fine-tuning on self-generated seed trajectories, while SFT-Oracle uses trajectories distilled from Qwen3-VL-32B-Instruct as an approximate SFT upper bound. ``Train Avg.'' reports the average number of training samples, and ``Overall'' denote the average accuracy, with subscripts indicating gains over SFT-Seed. Best results are in \textbf{bold}.}
	\footnotesize
	\label{tab:training-method-comparison}
	\setlength{\tabcolsep}{2.0pt}
	\resizebox{\textwidth}{!}{%
		\begin{tabular}{l c *{3}{>{\centering\arraybackslash}p{1.5cm}} l *{3}{>{\centering\arraybackslash}p{1.5cm}} l}
			\toprule
			\multirow{2}{*}{\textbf{Methods}} & \multirow{2}{*}{\textbf{\shortstack{Train\\Avg.}}} &
			\multicolumn{4}{c}{\textbf{Qwen2.5-VL-3B-Instruct}} &
			\multicolumn{4}{c}{\textbf{Qwen2.5-VL-7B-Instruct}} \\
			\cmidrule(lr){3-6} \cmidrule(lr){7-10}
			& & \textbf{SLAKE} & \textbf{VQA-RAD} & \textbf{Geo3K} & \textbf{Overall ($\Delta$)} & \textbf{SLAKE} & \textbf{VQA-RAD} & \textbf{Geo3K} & \textbf{Overall ($\Delta$)} \\
			\midrule
			SFT-Seed & 1.0K & 67.04 & 64.14 & 25.46 & 52.21 & 79.15 & 70.52 & 36.94 & 62.20 \\
			SFT-Oracle & 1.3K & 81.97 & 68.13 & 37.94 & 62.68\textcolor{green!50!black}{\scriptsize$\uparrow$10.47} & 82.25 & 70.12 & 41.43 & 64.60\textcolor{green!50!black}{\scriptsize$\uparrow$2.40} \\
			\midrule
			RFT & 25.5K & 79.15 & 70.12 & 28.79 & 59.35\textcolor{green!50!black}{\scriptsize$\uparrow$7.14} & 82.82 & 74.90 & 40.27 & 66.00\textcolor{green!50!black}{\scriptsize$\uparrow$3.80} \\
			\hdashline
			\noalign{\vskip 0.3pt}
			\rowcolor{lightgraybg}
			\multicolumn{10}{l}{STaR} \\
			Iteration 1 & 0.9K & 73.80 & 66.13 & 32.11 & 57.35\textcolor{green!50!black}{\scriptsize$\uparrow$5.14} & 80.00 & 71.31 & 37.44 & 62.92\textcolor{green!50!black}{\scriptsize$\uparrow$0.72} \\
			Iteration 2 & 1.0K & 76.90 & 65.34 & 31.95 & 58.06\textcolor{green!50!black}{\scriptsize$\uparrow$5.85} & 80.00 & 72.11 & 37.94 & 63.35\textcolor{green!50!black}{\scriptsize$\uparrow$1.15} \\
			Iteration 3 & 1.1K & 80.28 & 69.32 & 30.78 & 60.13\textcolor{green!50!black}{\scriptsize$\uparrow$7.92} & 84.23 & 69.72 & 37.10 & 63.68\textcolor{green!50!black}{\scriptsize$\uparrow$1.48} \\
			\hdashline
			\noalign{\vskip 0.3pt}
			\rowcolor{lightgraybg}
			\multicolumn{10}{l}{ReST\textsuperscript{EM}} \\
			Iteration 1 & 8.5K & 76.06 & 69.72 & 29.95 & 58.58\textcolor{green!50!black}{\scriptsize$\uparrow$6.37} & 82.82 & 73.31 & 35.77 & 63.97\textcolor{green!50!black}{\scriptsize$\uparrow$1.77} \\
			Iteration 2 & 9.9K & 79.38 & 71.31 & 31.45 & 60.71\textcolor{green!50!black}{\scriptsize$\uparrow$8.50} & 84.79 & 74.49 & 39.77 & 66.35\textcolor{green!50!black}{\scriptsize$\uparrow$4.15} \\
			Iteration 3 & 10.7K & 81.69 & 73.71 & 32.28 & 62.56\textcolor{green!50!black}{\scriptsize$\uparrow$10.35} & 84.51 & 75.30 & 38.94 & 66.25\textcolor{green!50!black}{\scriptsize$\uparrow$4.05} \\
			\hdashline
			\noalign{\vskip 0.3pt}
			\rowcolor{lightgraybg}
			\multicolumn{10}{l}{R3V} \\
			Iteration 1 & 18.5K & 78.21 & 65.74 & 29.62 & 57.86\textcolor{green!50!black}{\scriptsize$\uparrow$5.65} & 82.82 & 75.30 & 36.44 & 64.85\textcolor{green!50!black}{\scriptsize$\uparrow$2.65} \\
			Iteration 2 & 18.8K & 82.82 & 74.10 & 32.61 & 63.18\textcolor{green!50!black}{\scriptsize$\uparrow$10.97} & 86.48 & 75.30 & 38.44 & 66.74\textcolor{green!50!black}{\scriptsize$\uparrow$4.54} \\
			Iteration 3 & 18.7K & 81.41 & 69.32 & 32.78 & 61.17\textcolor{green!50!black}{\scriptsize$\uparrow$8.96} & 87.32 & 75.70 & 37.27 & 66.76\textcolor{green!50!black}{\scriptsize$\uparrow$4.56} \\
			\hdashline
			\noalign{\vskip 0.3pt}
			\rowcolor{lightgraybg}
			\multicolumn{10}{l}{VISTA} \\
			Iteration 1 & 7.7K & 80.85 & 74.10 & 32.28 & 62.41\textcolor{green!50!black}{\scriptsize$\uparrow$10.20} & 83.66 & 74.90 & 40.77 & 66.44\textcolor{green!50!black}{\scriptsize$\uparrow$4.24} \\
			Iteration 2 & 8.1K & 83.38 & 72.51 & 34.28 & 63.39\textcolor{green!50!black}{\scriptsize$\uparrow$11.18} & 84.79 & 75.30 & 41.26 & 67.12\textcolor{green!50!black}{\scriptsize$\uparrow$4.92} \\
			Iteration 3 & 8.3K & 84.23 & 76.10 & 37.27 & 65.87\textcolor{green!50!black}{\scriptsize$\uparrow$13.66} & 87.89 & 77.29 & 41.43 & 68.87\textcolor{green!50!black}{\scriptsize$\uparrow$6.67} \\
			\hdashline
			\noalign{\vskip 0.3pt}
			\rowcolor{cyan!5}
			\multicolumn{10}{l}{\textbf{Skill-$\pi$-SFT (Ours)}} \\
			Iteration 1  & 7.6K & 82.54 & 73.71 & 35.94 & 64.06\textcolor{green!50!black}{\scriptsize$\uparrow$11.85} & 84.79 & 76.49 & 40.93 & 67.40\textcolor{green!50!black}{\scriptsize$\uparrow$5.20} \\
			Iteration 2  & 3.2K & 84.23 & 75.30 & 37.60 & 65.71\textcolor{green!50!black}{\scriptsize$\uparrow$13.50} & 86.20 & 77.69 & 42.10 & 68.66\textcolor{green!50!black}{\scriptsize$\uparrow$6.46} \\
			Iteration 3  & 2.7K & \textbf{85.92} & \textbf{77.29} & 
			\textbf{38.77} & \textbf{67.33\textcolor{green!50!black}{\scriptsize$\uparrow$15.12}} & \textbf{88.73} & \textbf{78.09} & \textbf{42.93} & \textbf{69.92\textcolor{green!50!black}{\scriptsize$\uparrow$7.72}} \\
			\bottomrule
		\end{tabular}%
	}
	\vspace{-10pt}
\end{table}

\section{Experiments}

\subsection{Experimental Setup}

\textbf{Benchmarks.} 
We evaluate Skill-$\pi$ on ten multimodal reasoning benchmarks.
The controlled self-improvement experiments use SLAKE~\citep{slake}, VQA-RAD~\citep{vqarad}, and Geometry3K~\citep{geometry3k}; the broader comparison uses MathVerse~\citep{mathverse}, MATH-Vision~\citep{mathvision}, MathVista~\citep{mathvista}, We-Math~\citep{wemath}, HallusionBench~\citep{hallusionbench}, ChartQA~\citep{chartqa}, and MMMU~\citep{mmmu}.

\textbf{Baselines.}
We compare Skill-$\pi$ with four groups of baselines.
(1) Self-improvement methods include STaR~\citep{star}, ReST\textsuperscript{EM}~\citep{rest}, RFT~\citep{rft}, R3V~\citep{r3v}, and VISTA~\citep{vista}.
(2) Closed-source MLLMs include GPT-4o~\citep{gpt4o}, OpenAI-o1~\citep{openaio1}, and Claude 3.7 Sonnet~\citep{claude37}.
(3) Open-source general MLLMs include the Qwen2.5-VL~\citep{qwen25vl}, Qwen3-VL~\citep{qwen3vl}, InternVL2.5~\citep{internvl25}, and InternVL3~\citep{internvl3} families.
(4) Open-source reasoning MLLMs include R1-VL-7B~\citep{r1vl}, Vision-R1-7B~\citep{visionr1}, R1-OneVision-7B~\citep{r1onevision}, OpenVLThinker-7B~\citep{openvlthinker}, VLAA-Thinker-7B~\citep{vlaathinker}, MM-Eureka-Qwen-7B~\citep{mmeureka}, Thyme-VL-7B~\citep{thyme}, and ThinkLite-VL-7B~\citep{thinklite}.

\textbf{Training Details.}
For a fair comparison with self-improvement methods, we use an SFT-only variant, Skill-$\pi$-SFT, without subsequent RL optimization.
We follow the VISTA protocol~\citep{vista}, using the same Qwen2.5-VL-3B/7B backbones and data splits, with 10 rollouts per query, a sampling temperature of 1.0, a maximum generation length of 2,048, and 3 self-improvement rounds.
All models are trained for 3 epochs per round.
For the full Skill-$\pi$, we use Vision-SR1-Cold-9K for cold-start initialization and Vision-SR1-47K for RL post-training~\citep{visionsr1}.
The cold-start model is fully fine-tuned for 3 epochs with a peak learning rate of $1\times10^{-5}$, while RL post-training adopts LoRA with rank 64, a scaling factor of 128, and a learning rate of $1\times10^{-6}$.
For skill utilization, we retrieve five candidates, select two distinct skills, and sample eight responses per branch.
All experiments are conducted with bfloat16 precision on 8 NVIDIA A800 GPUs.
Additional implementation details are provided in Appendix~\ref{app:implementation}.

\begin{table}[!t]
	\centering
	\setlength{\belowcaptionskip}{5pt}
	\caption{Comparison with open-source and closed-source MLLMs across multimodal reasoning benchmarks. Skill-$\pi$-7B/8B are based on Qwen2.5-VL-7B/Qwen3-VL-8B, respectively.}
	\label{tab:comparison-with-reasoning-mllms}
	\footnotesize
	\setlength{\tabcolsep}{3.0pt}
	\resizebox{\linewidth}{!}{%
		\begin{tabular}{l *{8}{>{\centering\arraybackslash}p{1.45cm}}}
			\toprule
			\textbf{Model} & \textbf{MathVerse} & \textbf{MathVision} & \textbf{MathVista} & \textbf{WeMath} & \textbf{HallBench} & \textbf{ChartQA} & \textbf{MMMU} & \textbf{Avg.} \\
			\midrule
			\rowcolor{lightgraybg}
			\multicolumn{9}{c}{\textit{\textbf{Closed-Source MLLMs}}} \\
			GPT-4o & 50.8 & 30.4 & 63.8 & 68.8 & 55.0 & 85.7 & 69.1 & 60.5 \\
			OpenAI-o1 & 57.0 & 60.3 & 73.9 & -- & -- & 83.1 & 77.6 & -- \\
			Claude-3.7-Sonnet & 52.0 & 41.3 & 66.8 & 72.6 & 55.4 & 56.5 & 75.0 & 59.9 \\
			\midrule
			\rowcolor{lightgraybg}
			\multicolumn{9}{c}{\textit{\textbf{Open-Source General MLLMs}}} \\
			InternVL-2.5-8B & 39.5 & 19.7 & 64.4 & 53.5 & 61.7 & 79.1 & 62.7 & 54.4 \\
			InternVL-3-8B & 39.8 & 29.3 & 71.6 & 58.1 & 64.3 & 85.9 & 60.7 & 58.5 \\
			Qwen2.5-VL-7B & 46.3 & 25.1 & 67.8 & 62.1 & 65.0 & 83.5 & 58.6 & 58.3 \\
			Qwen2.5-VL-7B-TIR & 47.2 & 26.3 & 68.1 & 63.7 & 67.2 & 84.1 & 59.6 & 59.5 \\
			Qwen3-VL-8B & 62.1 & 53.9 & 77.2 & 72.5 & 72.1 & 84.6 & 69.6 & 70.3 \\
			Qwen3-VL-8B-TIR & 63.1 & 54.7 & 79.4 & 73.1 & 72.8 & 85.4 & 70.9 & 71.3 \\
			\midrule
			\rowcolor{lightgraybg}
			\multicolumn{9}{c}{\textit{\textbf{Open-Source Reasoning MLLMs}}} \\
			R1-VL-7B & 40.4 & 24.7 & 63.5 & 60.1 & 54.7 & 76.1 & 52.3 & 53.1 \\
			Vision-R1-7B & 51.9 & 30.7 & 73.5 & 73.9 & 68.8 & 79.8 & 50.5 & 61.3 \\
			R1-OneVision-7B & 46.4 & 29.9 & 64.1 & 61.8 & 67.5 & 77.8 & 52.9 & 57.2 \\
			OpenVLThinker-7B & 45.7 & 26.3 & 71.2 & 66.7 & 70.2 & 78.4 & 58.4 & 59.6 \\
			VLAA-Thinker-7B & 52.7 & 29.2 & 69.7 & 70.2 & 68.2 & 80.1 & 54.7 & 60.7 \\
			MM-Eureka-Qwen-7B & 50.5 & 27.9 & 73.6 & 67.4 & 66.9 & 82.1 & 52.7 & 60.2 \\
			ThinkLite-VL-7B & 52.1 & 32.9 & 75.1 & 69.3 & 70.9 & 84.8 & 55.5 & 62.9 \\
			Thyme-VL-7B & 51.3 & 27.6 & 70.0 & 39.3 & 71.0 & 86.1 & 54.7 & 57.1 \\
			\hdashline
			\rowcolor{cyan!5}
			\noalign{\vskip 2pt}
			\textbf{Skill-$\pi$-7B (Ours)} & 54.2 & 34.5 & 76.3 & 72.8 & 71.7 & 87.8 & 61.4 & 65.5 \\
			\rowcolor{cyan!5}
			\textbf{Skill-$\pi$-8B (Ours)} & 66.4 & 57.8 & 84.7 & 80.3 & 74.2 & 89.3 & 75.1 & 75.4 \\
			\bottomrule
		\end{tabular}%
	}
	\vspace{-10pt}
\end{table}
\vspace{-5pt}
\begin{table}[!t]
	\centering
	\setlength{\belowcaptionskip}{5pt}
	\caption{Performance of Skill-$\pi$ across self-improvement iterations based on Qwen2.5-VL-7B.}
	\label{tab:skillpi-iteration-performance}
	\footnotesize
	\setlength{\tabcolsep}{6.0pt}
	\resizebox{\linewidth}{!}{%
		\begin{tabular}{l *{8}{>{\centering\arraybackslash}p{1.3cm}}}
			\toprule
			\textbf{Model} & \textbf{MathVerse} & \textbf{MathVision} & \textbf{MathVista} & \textbf{WeMath} & \textbf{HallBench} & \textbf{ChartQA} & \textbf{MMMU} & \textbf{Avg.} \\
			\midrule
			Base model & 46.3 & 25.1 & 67.8 & 62.1 & 65.0 & 83.5 & 58.6 & 58.3 \\
			Cold-start (SFT) & 48.8 & 27.3 & 70.2 & 64.6 & 66.2 & 84.3 & 59.0 & 60.1 \\
			\hdashline
			\noalign{\vskip 2pt}
			\quad Iteration 1 & 50.7 & 29.8 & 72.3 & 67.5 & 68.1 & 85.5 & 59.9 & 62.0 \\
			\quad Iteration 2 & 52.5 & 32.2 & 74.3 & 70.2 & 69.9 & 86.7 & 60.7 & 63.8 \\
			\quad Iteration 3 & 54.2 & 34.5 & 76.3 & 72.8 & 71.7 & 87.8 & 61.4 & 65.5 \\
			\bottomrule
		\end{tabular}%
	}
\end{table}

\subsection{Main Results}

\textbf{Comparison with Self-Improvement Methods.}
Table~\ref{tab:training-method-comparison} compares Skill-$\pi$ with representative self-improvement training methods under the same Qwen2.5-VL-3B/7B backbones and training protocol.
For a fair comparison, we report Skill-$\pi$-SFT, an SFT-only variant of our framework without subsequent RL optimization.
Despite this simplified setting, Skill-$\pi$-SFT consistently outperforms STaR, ReST\textsuperscript{EM}, RFT, R3V, and VISTA across both model scales.
After 3 self-improvement rounds, it improves over SFT-Seed by +15.12\% and +7.72\% on the 3B and 7B models, respectively, exceeding the strongest competing method VISTA, while using 67.5\% fewer training samples than VISTA in the final round.
Moreover, the amount of training data required by Skill-$\pi$-SFT progressively decreases across rounds, whereas its performance continues to improve.
These results indicate that accumulating self-generated experience into reusable skills enables more effective and data-efficient policy improvement than repeatedly training on trajectory-level experience alone.

\textbf{Comparison with General and Reasoning MLLMs.}
Table~\ref{tab:comparison-with-reasoning-mllms} shows that Skill-$\pi$ improves both backbones across seven benchmarks.
Skill-$\pi$-7B improves the average score over Qwen2.5-VL-7B by 7.2\% and outperforms ThinkLite-VL-7B by 2.6\%.
The gains over the base model are largest on We-Math (+10.7\%) and MATH-Vision (+9.4\%), while extending to HallusionBench (+6.7\%), ChartQA (+4.3\%), and MMMU (+2.8\%).
With the stronger Qwen3-VL-8B backbone, Skill-$\pi$ improves over the base and its TIR variant by 5.1\% and 4.1\%, respectively, and leads all listed open-source models on every benchmark.
These results support the applicability of skill-based improvement across model scales and task domains.

\textbf{Iterative Self-Improvement.}
Table~\ref{tab:skillpi-iteration-performance} shows successive gains of 1.9\%, 1.8\%, and 1.7\% in the average score over three iterations.
Every benchmark improves at each round, yielding a cumulative gain of 5.4\% over the cold-start model.
The sustained gains indicate that the framework continues to benefit from successive rounds of skill-policy co-evolution, rather than obtaining its improvement only during initialization.

\subsection{Analysis}

\textbf{Effective skill reuse requires selection, utilization, and evolution.}
As shown in Table~\ref{tab:ablation-study}, removing skill selection, utilization, or evolution reduces the average score by 2.6\%, 3.2\%, and 2.8\%, respectively.
Every removal consistently degrades performance across all benchmarks, and the largest average drop is removing utilization, underscoring the importance of learning to apply retrieved knowledge.
The selection and evolution ablations further show that effective reuse depends on selecting relevant skills and updating the library as training proceeds.

\textbf{Stage-specific credit improves learning beyond answer rewards.}
As shown in Table~\ref{tab:ablation-study}, seeping the full workflow but disabling selection or evolution credit reduces the average score by 1.1\% or 1.7\%.
Disabling both increases the loss to 2.3\%, showing that each signal contributes even when the other remains active.
Therefore, answer-based optimization therefore does not fully replace direct feedback on skill selection and evolution, despite preserving both stages in the workflow.

\begin{figure}[!t]
	\centering
	\includegraphics[width=\textwidth]{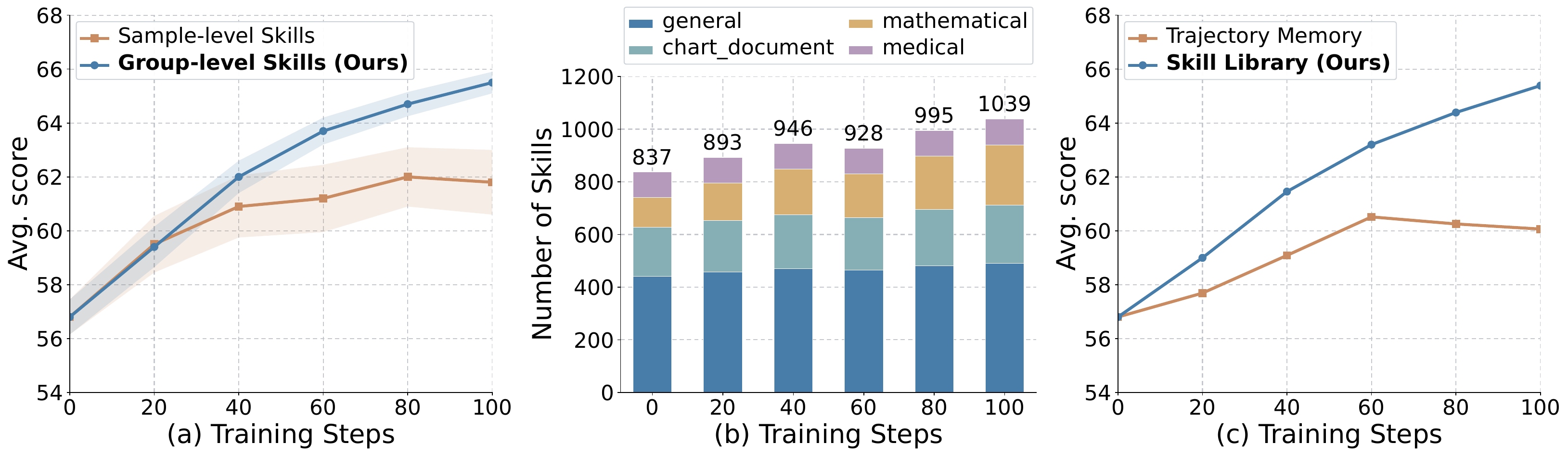}
	\vspace{-10pt}
	\caption{Skill abstraction and library dynamics during training. (a) Group-level versus sample-level skill construction. (b) Skill counts across four domains; labels indicate library totals. (c) Skill-library versus trajectory-memory performance. Shaded regions indicate standard deviation.}
	\label{fig:fig3} 
	\vspace{-3pt}
\end{figure}

\textbf{Shared skill abstraction sustains gains as isolated experiences plateau.}
Group-level skills continue improving as sample-level skills plateau, yielding an approximately 3.7\% final advantage in Fig.~\ref{fig:fig3}(a).
Likewise, the skill library sustains gains while trajectory memory levels off, reaching an approximately 5.3\% final advantage in Fig.~\ref{fig:fig3}(c).
Both comparisons favor consolidating shared reasoning patterns over retaining isolated experiences.

\textbf{Continued improvement does not require monotonic library growth.}
Fig.~\ref{fig:fig3}(b) shows that the library grows from 837 to 1,039 skills across four domains, with a temporary decrease from 946 to 928.
Performance continues to improve over this interval in Figs.~\ref{fig:fig3}(a) and~\ref{fig:fig3}(c), so a larger library is not necessary for every gain.
This suggests that Skill-$\pi$ benefits from selective refinement and consolidation rather than indiscriminate library expansion.

\begin{table}[!t]
	\centering
	\setlength{\belowcaptionskip}{5pt}
	\caption{Ablation study of Skill-$\pi$ on multimodal reasoning benchmarks. We evaluate the contributions of skill selection, skill utilization, skill evolution, and stage-specific credit assignment.}
	\label{tab:ablation-study}
	\footnotesize
	\setlength{\tabcolsep}{3.0pt}
	\resizebox{\linewidth}{!}{%
		\begin{tabular}{l *{8}{>{\centering\arraybackslash}p{1.5cm}}}
			\toprule
			\textbf{Setting} & \textbf{MathVerse} & \textbf{MathVision} & \textbf{MathVista} & \textbf{WeMath} & \textbf{HallBench} & \textbf{ChartQA} & \textbf{MMMU} & \textbf{Avg.} \\
			\midrule
			\textbf{Skill-$\pi$} & 54.2 & 34.5 & 76.3 & 72.8 & 71.7 & 87.8 & 61.4 & 65.5 \\
			\midrule
			\quad w/o Skill Selection & 51.8 & 30.9 & 73.4 & 69.0 & 69.0 & 86.2 & 60.3 & 62.9 \\
			\quad w/o Skill Utilization & 51.0 & 30.3 & 72.6 & 68.0 & 68.6 & 85.7 & 60.0 & 62.3 \\
			\quad w/o Skill Evolution & 51.4 & 30.9 & 73.2 & 68.4 & 69.0 & 86.0 & 60.1 & 62.7 \\
			\hdashline
			\noalign{\vskip 2pt}
			\quad w/ $\lambda_{\mathrm{sel}}=0$ & 53.1 & 33.1 & 75.0 & 71.1 & 70.5 & 87.1 & 61.0 & 64.4 \\
			\quad w/ $\lambda_{\mathrm{evo}}=0$ & 52.5 & 32.2 & 74.5 & 70.2 & 70.1 & 86.7 & 60.6 & 63.8 \\
			\quad w/ $\lambda_{\mathrm{sel}}=\lambda_{\mathrm{evo}}=0$ & 52.0 & 31.5 & 73.6 & 69.5 & 69.4 & 86.2 & 60.4 & 63.2 \\
			\midrule
			Cold-start (SFT) & 48.8 & 27.3 & 70.2 & 64.6 & 66.2 & 84.3 & 59.0 & 60.1 \\
			Base Model  & 46.3 & 25.1 & 67.8 & 62.1 & 65.0 & 83.5 & 58.6 & 58.3 \\
			\bottomrule
		\end{tabular}%
	}
\end{table}

\section{Conclusion}

We introduced Skill-$\pi$, a skill-policy co-evolution framework that preserves self-generated multimodal experience as transferable reasoning skills.
Its central principle is that successful experience should guide future exploration through reusable strategies, and also improve the parametric policy.
By abstracting related successes into a persistent library, Skill-$\pi$ transfers strategies to previously unresolved samples and incorporates newly recovered experience into subsequent evolution.
Stage-specific credit trains a shared policy to select, utilize, and evolve skills according to their downstream consequences.
Controlled SFT experiments show improved evolutionary and data efficiency, while the full framework improves both backbones across seven multimodal reasoning benchmarks.
Ablations support the contributions of skill selection, utilization, and evolution, and show that answer rewards alone do not recover the benefits of stage-specific credit.
Together, these results support reusable skill abstraction as a means of sustaining multimodal self-improvement beyond repeated learning from isolated trajectories.
The present evaluation focuses on tasks with verifiable answers and a finite number of evolution rounds, while open-ended feedback and longer-term skill reuse remain future directions.

\section*{AI use statement}

In this work, we used generative AI tools to assist with language polishing, sentence restructuring, and improving the clarity and conciseness of the manuscript. We also used generative AI tools for code review, including checking implementation logic, identifying potential bugs, and suggesting improvements to code readability and organization. All AI-assisted code changes were manually reviewed and tested by the authors before use.

\section*{Reproducibility statement}

We document the data subsets, training procedures, evaluation protocols, and software frameworks in Appendix~\ref{app:implementation}, with numerical configurations in Table~\ref{tab:training-hyperparameters}.
All training and evaluation data used in this work are drawn from publicly available datasets.
Skill construction, retrieval and utilization, and library evolution are detailed in Appendices~\ref{app:skill-construction}, \ref{app:skill-utilization}, and~\ref{app:skill-evolution}, including prompts and update rules.
Algorithm~\ref{alg:skillpi} summarizes the training procedure, and Appendix~\ref{app:stage-credit-derivation} provides the derivation of stage-specific credit assignment.
Hardware requirements and computational costs are reported in Appendix~\ref{app:computation-resource}.
We will release the complete codebase and all supporting implementation files required to reproduce our experiments after acceptance.

\bibliography{iclr2027_conference}
\bibliographystyle{iclr2027_conference}

\clearpage
\appendix
\makeatletter
\let\skillpi@addcontentsline\addcontentsline
\renewcommand{\addcontentsline}[3]{%
  \def\skillpi@target{#1}\def\skillpi@toc{toc}%
  \ifx\skillpi@target\skillpi@toc
    \skillpi@addcontentsline{atoc}{#2}{#3}%
  \else
    \skillpi@addcontentsline{#1}{#2}{#3}%
  \fi}
\section*{Appendix Contents}
\begingroup
\setcounter{tocdepth}{2}
\@starttoc{atoc}
\endgroup
\makeatother
\clearpage

\section{Implementation Details}
\label{app:implementation}

\paragraph{Data Details.}
For the controlled comparison with self-improvement methods in Table~\ref{tab:training-method-comparison}, we follow the same data processing and evaluation protocol as VISTA~\citep{vista}. The three datasets and their corresponding subsets are described below.
\begin{itemize}[leftmargin=10pt,labelindent=0pt,itemindent=0pt]
    \item \textbf{SLAKE}~\citep{slake} is a bilingual medical visual question answering (VQA) benchmark containing both open-ended and closed-ended questions across multiple imaging modalities and anatomical regions. It requires models to interpret medical images in conjunction with the question. Following VISTA, we retain only the closed-ended English questions and their corresponding answers, resulting in 1,681 training samples and 355 test samples.

    \item \textbf{VQA-RAD}~\citep{vqarad} contains 2,248 question--answer pairs associated with 315 radiology images. Its questions include open-ended responses and binary yes/no answers, requiring image interpretation in a clinical context. We use the same closed-ended subset as VISTA for both training and evaluation, with 940 training samples and 251 test samples.

    \item \textbf{Geometry3K}~\citep{geometry3k} contains 3,002 geometry problems that combine textual statements with geometric diagrams. Solving these problems requires relating the quantities and spatial relationships in the diagram to the mathematical constraints in the question. Following VISTA, we use the open-ended variant\footnote{\url{https://huggingface.co/datasets/hiyouga/geometry3k}}, in which the original multiple-choice problems are converted into questions requiring a directly generated answer. The training and test sets contain 2,101 and 601 samples, respectively.
\end{itemize}
No additional data filtering or re-splitting is introduced in this controlled setting.
The per-benchmark baseline results in Table~\ref{tab:training-method-comparison} are taken from VISTA~\citep{vista}.
The $3\times$ and $2.7\times$ efficiency ratios compare Skill-$\pi$-SFT with the mean of ReST\textsuperscript{EM}, R3V, and VISTA, measuring evolution rounds to matched performance and retained training trajectories per round, respectively.

For the broader multimodal reasoning evaluation in Table~\ref{tab:comparison-with-reasoning-mllms}, we use the following seven benchmarks, covering visual mathematics, hallucination, chart reasoning, and multidisciplinary understanding. We follow their official evaluation splits unless otherwise specified.
\begin{itemize}[leftmargin=10pt,labelindent=0pt,itemindent=0pt]
    \item \textbf{MathVerse}~\citep{mathverse} assesses whether models use diagram evidence when solving visual mathematics problems. It contains 2,612 source problems covering plane geometry, solid geometry, and functions, with each problem adapted into six versions that vary the information supplied through text and images. These versions range from text-only questions to problems whose essential information is available only in the diagram, enabling analysis of the dependence on visual evidence.

    \item \textbf{MATH-Vision}~\citep{mathvision} contains 3,040 visually grounded mathematical problems collected from mathematics competitions. The benchmark spans 16 mathematical categories and five difficulty levels. It evaluates the ability to combine visual interpretation with mathematical reasoning across problems of increasing complexity.

    \item \textbf{MathVista}~\citep{mathvista} contains 6,141 examples drawn from 31 datasets, including 28 existing datasets and three newly constructed collections: IQTest, FunctionQA, and PaperQA. Its visual contexts include geometry diagrams, function plots, scientific figures, and visual puzzles. The benchmark covers textbook question answering, visual question answering, geometry problem solving, math word problems, and figure question answering, providing a diverse assessment of mathematical reasoning grounded in visual inputs.

    \item \textbf{We-Math}~\citep{wemath} contains approximately 6,500 visual mathematics problems organized around 67 knowledge concepts across five levels of granularity. It decomposes composite problems into subproblems associated with the required concepts, allowing the benchmark to distinguish knowledge deficiencies from failures to combine or generalize that knowledge. Its diagnostic framework examines insufficient knowledge, inadequate generalization, complete mastery, and rote memorization beyond final-answer correctness.

    \item \textbf{HallusionBench}~\citep{hallusionbench} evaluates image-context reasoning with an emphasis on language hallucination and visual illusion. It comprises 346 images and 1,129 questions constructed by human experts. Related questions and visual control groups probe whether responses remain consistent with the actual image content, allowing analysis of failures caused by misleading visual cues or language-based expectations.

    \item \textbf{ChartQA}~\citep{chartqa} evaluates question answering that combines chart interpretation with numerical and logical reasoning. The dataset includes approximately 9,600 human-written questions and 23,100 questions generated from human-written chart summaries. Answering these questions requires identifying relevant chart elements and relating their values, often through arithmetic or comparison. We use the official evaluation data for the broader comparison.

    \item \textbf{MMMU}~\citep{mmmu} evaluates multimodal understanding and reasoning that require college-level subject knowledge. It covers 30 subjects and 183 subfields, with heterogeneous visual inputs such as charts, diagrams, maps, tables, musical notation, and chemical structures. The questions test the integration of specialized knowledge with visual evidence across disciplines. We report results on the validation set because the test-set ground-truth labels are not publicly available.
\end{itemize}

\begin{promptbox}{System Prompt: Universal Multimodal Reasoning}
	You are a helpful assistant solving multimodal reasoning problems.
	Use the image, question, and options when provided to identify the relevant
	visual evidence and derive the answer through any necessary recognition,
	comparison, calculation, or reasoning.
	Use domain knowledge only when necessary, and do not assume visual facts
	unsupported by the image or question.
	Keep the reasoning concise and directly relevant to the answer.
	
	Output exactly two XML elements and nothing else:
	first a \texttt{<think>} element closed with \texttt{</think>},
	then an \texttt{<answer>} element closed with \texttt{</answer>}.
	The \texttt{<answer>} element must contain only the final answer in the format
	required by the question.
	Place no text before \texttt{<think>} and no text after \texttt{</answer>}.
\end{promptbox}

\paragraph{Training Details.}
\label{app:training-details}
Table~\ref{tab:training-hyperparameters} summarizes the complete training and skill-library configurations.
For the controlled self-improvement comparison, we follow the VISTA protocol~\citep{vista} and use Qwen2.5-VL-3B-Instruct and Qwen2.5-VL-7B-Instruct as the base models.
Specifically, we adopt the same rollout budget, sampling configuration, number of self-improvement iterations, and SFT schedule as VISTA~\citep{vista}.
Following its Qwen2.5-VL setting, only the LLM backbone is updated during SFT, while the vision encoder and multimodal projector remain frozen.
Training is implemented with LLaMA-Factory\footnote{\url{https://github.com/hiyouga/LlamaFactory}}.
This controlled setting is used for the comparison in Table~\ref{tab:training-method-comparison}, where Skill-$\pi$-SFT excludes subsequent RL optimization.

For the full Skill-$\pi$, we initialize the policy on Vision-SR1-Cold-9K and perform subsequent RL post-training on Vision-SR1-47K~\citep{visionsr1}.
The cold-start stage uses full-parameter fine-tuning, whereas RL is implemented with VERL\footnote{\url{https://github.com/volcengine/verl}} and vLLM for on-policy rollout generation, with LoRA applied to the attention projection layers.
The shared policy is optimized using the stage-masked GRPO objective described in Sec.~\ref{method:evolution}.
For skill-guided interaction, semantic retrieval first returns a candidate skill set after visual-state filtering, from which the policy selects two distinct skills to form two branches.
Each branch selects one skill and performs multiple utilization rollouts under the fixed skill-conditioned context.
The resulting branch structure provides the comparison groups used for stage-specific selection and utilization credit.
The same cross-sample grouping criterion is used for initial skill construction and subsequent library consolidation.
Skill utility is initialized and updated online according to the empirical reuse statistics described in Sec.~\ref{app:skill-evolution}.
All numerical configurations are reported in Table~\ref{tab:training-hyperparameters}.

\paragraph{Evaluation Details.}
We use MLLMEvalKit\footnote{\url{https://github.com/open-compass/MLLMEvalKit}} for model evaluation and follow the official evaluation protocol of each benchmark.
For the controlled comparison on SLAKE, VQA-RAD, and Geometry3K, we follow VISTA and evaluate all models in a zero-shot manner on the corresponding test sets using greedy decoding.
For the broader benchmark evaluation, we use the official evaluation split of each dataset, except for MMMU where the validation split is used.
Benchmark-specific answer extraction, normalization, and scoring are handled by MLLMEvalKit and the corresponding official evaluators.

\begingroup
\makeatletter\setlength{\@fptop}{0pt}\makeatother
\begin{table}[!htbp]
\centering
\small
\setlength{\tabcolsep}{4pt}
\renewcommand{\arraystretch}{1.02}
\caption{Training and skill-library hyperparameters.}
\label{tab:training-hyperparameters}
\begin{tabular}{@{}>{\raggedright\arraybackslash}p{0.13\linewidth}>{\raggedright\arraybackslash}p{0.47\linewidth}>{\raggedright\arraybackslash}p{0.30\linewidth}@{}}
\toprule
Stage & Hyperparameter / setting & Value \\
\midrule
SFT-only & Base models & Qwen2.5-VL-3B/7B-Instruct \\
 & Self-improvement iterations & 3 \\
 & Training epochs per iteration & 3 \\
 & Reasoning trajectories per query & 10 \\
 & Sampling temperature & 1.0 \\
 & Maximum response length & 2,048 tokens \\
 & Global batch size & 32 \\
 & Peak learning rate & $1\times10^{-5}$ \\
 & Maximum image resolution & $512\times512$ \\
 & Parameter update & LLM backbone only \\
\midrule
Cold-start & Training data & Vision-SR1-Cold-9K \\
 & Parameter update & Full fine-tuning \\
 & Optimizer & AdamW \\
 & Training epochs & 3 \\
 & Peak learning rate & $1\times10^{-5}$ \\
 & Weight decay & 0.01 \\
 & Warmup ratio & 0.05 \\
 & Per-device batch size & 1 \\
 & Gradient accumulation steps & 16 \\
 & Maximum response length & 2,048 tokens \\
\midrule
RL & Training data & Vision-SR1-47K \\
 & Parameter update & LoRA \\
 & LoRA rank & 64 \\
 & LoRA scaling factor & 128 \\
 & LoRA dropout & 0.05 \\
 & LoRA target modules & \texttt{q\_proj}, \texttt{k\_proj}, \texttt{v\_proj}, \texttt{o\_proj} \\
 & Learning rate & $1\times10^{-6}$ \\
 & Maximum prompt length & 2,048 tokens \\
 & Maximum response length & 8,192 tokens \\
 & GRPO clipping ratio & 0.20 \\
 & KL coefficient & $\beta=0.001$ \\
 & Selection objective weight & $\lambda_{\mathrm{sel}}=0.3$ \\
 & Evolution objective weight & $\lambda_{\mathrm{evo}}=0.5$ \\
\midrule
Skills & Question-grouping similarity threshold & $\tau_{\mathrm{grp}}=0.80$ \\
 & Skill-selection branches per query & $K=2$ \\
 & Utilization rollouts per branch & $G=8$ \\
 & Minimum unique samples per construction group & $m=5$ \\
 & Minimum unique samples per evolution group & 5 \\
 & Refinement similarity threshold & 0.80 \\
 & Initial empirical utility & $u_0=0.50$ \\
 & Utility EMA coefficient & $\alpha=0.10$ \\
 & Retrieved candidate skills per query & 5 \\
 & Total utilization rollouts per query & $KG=16$ \\
\midrule
Hardware & Numerical precision & bfloat16 \\
 & GPU configuration & 8 NVIDIA A800 GPUs; 80 GB each \\
\bottomrule
\end{tabular}
\vspace{3pt}
\begin{minipage}{\linewidth}\footnotesize
The grouping threshold and minimum support apply to both initial skill construction and later consolidation.
Each query selects two distinct skills and uses eight utilization rollouts per branch, for 16 rollouts in total.
\end{minipage}
\end{table}

\FloatBarrier
\endgroup

\section{Additional Analysis}

\paragraph{Metric Definitions.}
The average score in Tables~\ref{tab:credit-assignment} and
\ref{tab:skill-selection} evaluates the final model on the same seven benchmarks
as Table~\ref{tab:comparison-with-reasoning-mllms}:
\begin{equation}
 \mathrm{Avg.Acc.}=\frac{1}{D}\sum_{d=1}^{D}\mathrm{Acc}_d,
 \qquad D=7.
 \label{eq:analysis-average}
\end{equation}
The benchmarks are MathVerse, MATH-Vision, MathVista, We-Math,
HallusionBench, ChartQA, and MMMU. The remaining metrics assess skill-guided
interaction on an analysis set of $N_{\mathrm{ana}}$ queries, rather than
the final-model benchmark average. Rates below are multiplied by 100 when
reported as percentages.

\textbf{Guided Success} is query-level success under the full $K G=16$
rollout budget, with $K=2$ selected skills and $G=8$ trajectories per branch:
\begin{equation}
 S_i^{\mathrm{guided}}=\mathbb I\!\left[\max_{k,g}r_{i,k,g}=1\right],
 \qquad
 \mathrm{GuidedSuccess}=\frac{1}{N_{\mathrm{ana}}}
 \sum_{i=1}^{N_{\mathrm{ana}}}S_i^{\mathrm{guided}}.
 \label{eq:guided-success-metric}
\end{equation}
Its denominator includes the entire analysis set, unlike the recovery metric
in Figure~\ref{fig:skill-reuse-analysis}, which uses an initial $0/5$ unresolved
subset and five guided rollouts.

\textbf{Selection Quality} measures whether the two selected skills include a
downstream-optimal candidate from the retrieved top five. Evaluating every
candidate with $G_{\mathrm{eval}}=G=8$ rollouts defines
\begin{equation}
 \begin{gathered}
 q_{i,j}=\frac{1}{G_{\mathrm{eval}}}\sum_g r_{i,j,g}^{\mathrm{eval}},
 \quad \mathcal B_i^\star=\operatorname*{arg\,max}_{j\in\mathcal B_i}q_{i,j},
 \\
 \mathrm{SelectionQuality}=\frac{1}{N_{\mathrm{ana}}}\sum_i
 \mathbb I[\mathcal K_i^{\mathrm{selected}}\cap\mathcal B_i^\star\ne\varnothing].
 \end{gathered}
 \label{eq:selection-quality-metric}
\end{equation}
Here $\mathcal K_i^{\mathrm{selected}}$ contains the selected candidate IDs;
all tied maxima count as optimal. This top-two hit rate requires evaluation
of all five candidates, beyond the two selected branches.

\textbf{Harm Rate} is the fraction of unguided-solvable queries for which
all guided rollouts fail. With $S_i^{\mathrm{base}}$ denoting unguided success
on the same query and policy checkpoint,
\begin{equation}
 \mathrm{HarmRate}=\frac{\sum_i\mathbb I[
 S_i^{\mathrm{base}}=1\land S_i^{\mathrm{guided}}=0]}
 {\sum_i\mathbb I[S_i^{\mathrm{base}}=1]}.
 \label{eq:harm-rate-metric}
\end{equation}
The unguided condition uses the same total budget of 16 rollouts, with success
defined by at least one correct response. If no unguided queries succeed,
this conditional rate is undefined.

\subsection{Analysis of Credit Assignment}
\label{app:credit-assignment}

We further examine whether the stage-specific credit assignment in Skill-$\pi$
is necessary beyond applying a standard trajectory-level GRPO objective.
Table~\ref{tab:credit-assignment} compares our design with three alternatives.
Flat Trajectory-Level GRPO places all skill-conditioned trajectories of the same
task into a single comparison group, without distinguishing skill selection from
skill utilization.
Shared Task-Level Advantage uses the same task-level learning signal for both
stages, while Utilization-Only GRPO optimizes skill-conditioned reasoning without
assigning an explicit selection credit.

Stage-Specific Credit achieves the highest average accuracy of 65.5\%, compared
with 63.6\%, 64.2\%, and 63.9\% for the three alternatives, respectively.
It also yields the highest guided success rate and selection quality.
These results indicate that directly comparing trajectories generated under
different skill decisions introduces a less precise learning signal.
Separating branch-level skill selection from within-branch skill utilization
provides more informative credit for the corresponding decisions.

\subsection{Analysis of Skill Retrieval and Selection}
\label{app:skill-selection}

We next evaluate how the retrieved skill candidates should be selected before
skill-conditioned reasoning.
Table~\ref{tab:skill-selection} compares the learned policy selection in
Skill-$\pi$ with random selection, direct Top-1 similarity retrieval, and a
variant without visual-state filtering.
Random Skill samples one skill from the retrieved candidates, while Top-1
Similarity directly uses the candidate with the highest semantic similarity
without policy-based applicability judgment. All strategies use 16 utilization
rollouts per query; one-skill baselines allocate the full budget to that skill.
The variant without visual-state filtering performs semantic retrieval and
policy selection over the full skill library.

Direct similarity retrieval improves over random skill selection, increasing
the average accuracy from 61.8\% to 63.4\%, but remains below the 65.5\%
achieved by Policy Selection.
Removing visual-state filtering reaches 64.1\%, showing that learned selection
can reject some semantically similar but structurally less compatible skills,
while the explicit visual-state constraint further improves candidate quality.
Policy Selection also reduces the harm rate from 8.7\% under random selection
and 6.3\% under Top-1 similarity to 3.2\%.
This result suggests that semantic similarity alone is insufficient to determine
skill applicability, and that combining structural compatibility with learned
selection leads to more reliable skill reuse.

\begin{table}[!t]
	\centering
	\caption{Comparison of different credit assignment strategies.
		Stage-specific credit separates the learning signals for skill selection
		and skill utilization according to their corresponding downstream outcomes.}
	\label{tab:credit-assignment}
	\small
	\setlength{\tabcolsep}{6pt}
	\begin{tabular}{lccc}
		\toprule
		\textbf{Credit Assignment} &
		\textbf{Avg. Acc.} &
		\textbf{Guided Success} &
		\textbf{Selection Quality} \\
		\midrule
		Flat Trajectory-Level GRPO      & 63.6 & 58.9 & 61.7 \\
		Shared Task-Level Advantage     & 64.2 & 60.1 & 63.4 \\
		Utilization-Only GRPO           & 63.9 & 60.5 & 60.8 \\
		\textbf{Stage-Specific (Ours)}  & \textbf{65.5} & \textbf{62.8} & \textbf{66.1} \\
		\bottomrule
	\end{tabular}
\end{table}

\begin{table}[!t]
	\centering
	\caption{Effect of skill retrieval and selection strategies.
		Learned skill selection improves downstream performance while reducing
		harmful use of retrieved skills.}
	\label{tab:skill-selection}
	\small
	\setlength{\tabcolsep}{7pt}
	\begin{tabular}{lccc}
		\toprule
		\textbf{Selection Strategy} &
		\textbf{Avg. Acc.} &
		\textbf{Guided Success} &
		\textbf{Harm Rate} \\
		\midrule
		Random Skill                    & 61.8 & 54.6 & 8.7 \\
		Top-1 Similarity                & 63.4 & 58.2 & 6.3 \\
		w/o Visual-State Filter         & 64.1 & 59.7 & 5.5 \\
		\textbf{Policy Selection (Ours)} & \textbf{65.5} & \textbf{62.8} & \textbf{3.2} \\
		\bottomrule
	\end{tabular}
\end{table}

\begin{figure}[t]
	\centering
	\includegraphics[width=\textwidth]{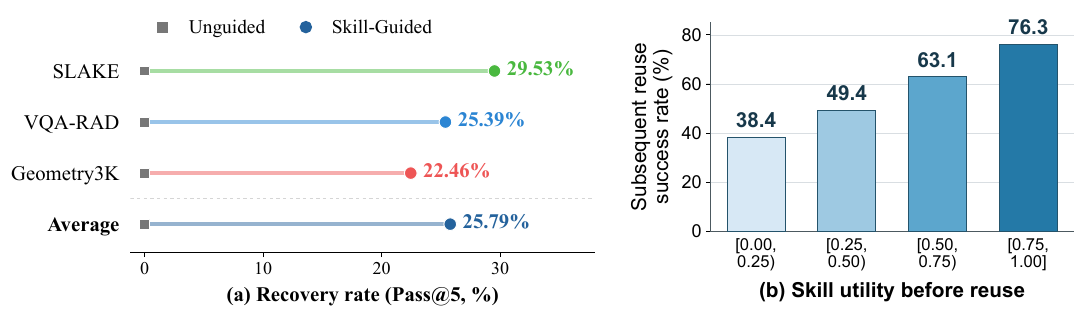}
	\caption{Complementary evidence for cross-instance skill reuse.
		\textbf{(a)} Recovery of previously unresolved queries. For each dataset,
		we select queries for which all five initial unguided rollouts are
		incorrect and report the fraction with at least one correct response in
		five skill-guided rollouts. Average denotes the unweighted mean across
		datasets; the unguided rate is zero by subset construction.
		\textbf{(b)} Relationship between skill utility and subsequent reuse
		success. Skills are grouped by the utility recorded before reuse, and
		the success rate is measured on the subsequent interactions.}
	\label{fig:skill-reuse-analysis}
\end{figure}

\subsection{Analysis of Capability Expansion and Skill Utility}

Figure~\ref{fig:skill-reuse-analysis} examines whether the retrieved skills
function as reusable cross-instance experience rather than only as descriptions
of their source trajectories. On the subset for which all five initial unguided
rollouts failed, skill-guided sampling recovered 29.53\%, 25.39\%, and 22.46\%
of queries on SLAKE, VQA-RAD, and Geometry3K, respectively, corresponding to an
unweighted average of 25.79\% (Figure~\ref{fig:skill-reuse-analysis}a). Because
the unguided value is fixed at zero by the subset definition, this result should
be interpreted as conditional recovery under the same five-rollout budget, not
as an independent unguided reevaluation or an estimate of the overall accuracy
gain.

The utility analysis provides a complementary view of reuse reliability. Using
the utility value available before each reuse avoids incorporating the outcome
being evaluated into its predictor. The subsequent success rate increases
monotonically from 38.4\% in the lowest-utility bucket to 76.3\% in the
highest-utility bucket (Figure~\ref{fig:skill-reuse-analysis}b). This trend is
consistent with interpreting $u_j$ as an empirical transferability signal and
supports retaining reuse outcomes in skill evolution and library
consolidation. Together with the selection results in
Table~\ref{tab:skill-selection}, these findings indicate that reliable reuse
depends both on selecting a structurally compatible candidate and on preserving
strategies with favorable downstream histories. Since only aggregate bucket
rates are available, however, the utility trend establishes an association and
does not by itself demonstrate causality or statistical significance.

\begin{table}[!t]
	\centering
	\caption{Computation resources across self-improvement iterations.
		Total GPU-h sums rollout, GRPO, and skill operations.}
	\label{tab:computation-resource}
	\small
	\setlength{\tabcolsep}{5pt}
	\renewcommand{\arraystretch}{1.15}
	\begin{tabular}{lccccc}
		\toprule
		Round & \makecell{Avg. rollout\\length} & \makecell{Rollout\\GPU-h} &
		\makecell{GRPO\\GPU-h} & \makecell{Skill operations\\GPU-h} &
		\makecell{Total\\GPU-h} \\
		\midrule
		Iter. 1 & 735 tokens & 37.6 & 19.2 & 6.4 & \textbf{63.2} \\
		Iter. 2 & 692 tokens & 35.2 & 18.6 & 6.8 & \textbf{60.6} \\
		Iter. 3 & 648 tokens & 33.4 & 18.0 & 7.2 & \textbf{58.6} \\
		\bottomrule
	\end{tabular}
\end{table}

\subsection{Computation Resource Analysis}
\label{app:computation-resource}

Table~\ref{tab:computation-resource} summarizes the computational cost of
the three self-improvement iterations. From the first to the third iteration,
average rollout length decreases by $11.8\%$, accompanied by reductions of
$11.2\%$ in rollout GPU-hours and $6.3\%$ in GRPO GPU-hours.
Although skill operations become $12.5\%$ more expensive, they account for
only $10.1\%$--$12.3\%$ of each iteration's total GPU-hours.
The reductions in rollout and optimization costs therefore outweigh the
additional skill-processing cost, lowering total GPU-hours by $7.3\%$.
These measurements show that maintaining and evolving the skill library does
not lead to increasing total cost across the reported iterations; however,
they do not isolate whether skill reuse itself causes the shorter rollouts.

\begin{figure}[!t]
	\centering
	\includegraphics[width=0.8\textwidth]{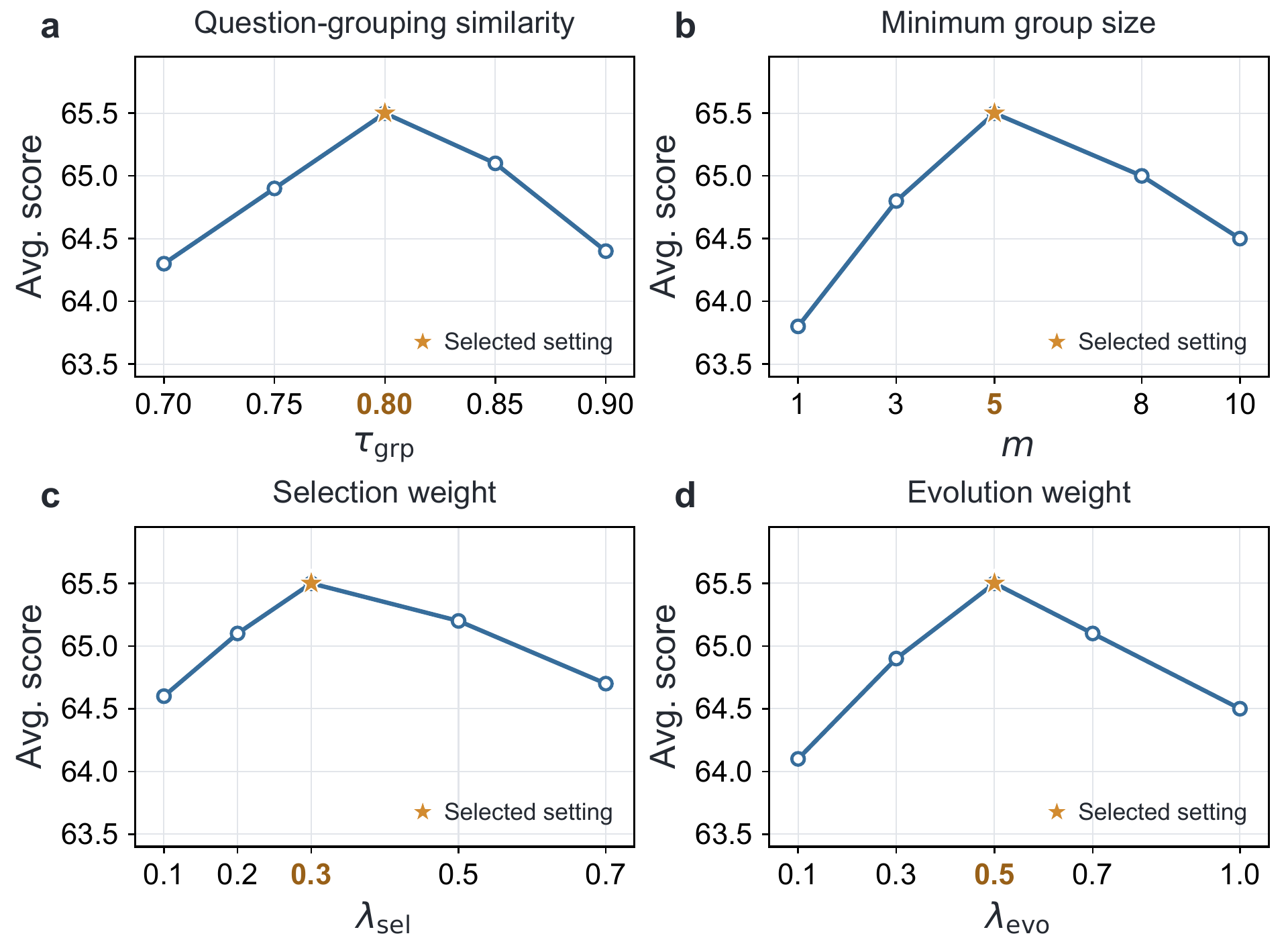}
	\caption{Hyperparameter sensitivity of Skill-$\pi$.
		Average score (\%) as a function of \textbf{(a)} question-grouping similarity,
		\textbf{(b)} minimum group size, \textbf{(c)} selection weight, and
		\textbf{(d)} evolution weight. Stars mark the selected settings;
		all panels share the same vertical scale.}
	\label{fig:hyperparameter-ablation}
\end{figure}

\subsection{Hyperparameter Sensitivity}
\label{app:hyperparameter-sensitivity}

Figure~\ref{fig:hyperparameter-ablation} examines four hyperparameters governing
skill construction and reinforcement learning.
For question grouping, $\tau_{\mathrm{grp}}=0.80$ improves the average score by
$1.2\%$ and $1.1\%$ over the lowest and highest tested thresholds, respectively.
Similarly, $m=5$ improves over singleton groups by $1.7\%$, while increasing
$m$ to ten reduces the score by $1.0\%$.
These patterns are consistent with a trade-off between grouping compatible
experiences and retaining enough examples to extract reusable strategies.
For reward weighting, $\lambda_{\mathrm{sel}}=0.3$ and
$\lambda_{\mathrm{evo}}=0.5$ yield the highest scores in their respective sweeps,
improving over the lowest tested weights by $0.9\%$ and $1.4\%$.
Further increasing either weight reduces performance, suggesting that stronger
auxiliary incentives do not necessarily improve task learning.
Across all four sweeps, the nearest tested settings on either side of the peak
remain within $0.7\%$ of the best score, indicating moderate local sensitivity.
All differences here denote absolute changes on the percentage scale.

\subsection{Matched Training and Same-Checkpoint Retrieval Evaluation}
\label{app:matched-controls}
We train a no-skill GRPO control from the same Qwen2.5-VL-7B-Instruct cold-start checkpoint using Vision-SR1-47K, the same number of policy updates, and 16 answer rollouts per query.
We also evaluate the final Skill-$\pi$ checkpoint with retrieval disabled and enabled, using the same greedy answer decoding and answer-length limit; retrieval supplies one selected skill from the frozen training-derived library.
Table~\ref{tab:matched-controls} reports the results on all seven benchmarks, together with the cold-start model and Vision-SR1.
Without retrieval, Skill-$\pi$ reaches 64.3\%, compared with 62.4\% for no-skill GRPO and 63.2\% for Vision-SR1.
Retrieval raises the same checkpoint to 65.5\%, adding 1.2 percentage points. These gains hold across all seven benchmarks.

\begin{table}[!htbp]
\centering
\setlength{\belowcaptionskip}{5pt}
\caption{Matched training controls and same-checkpoint retrieval evaluation on the seven benchmarks. All scores are percentages. Avg. is the unweighted seven-benchmark mean.}
\label{tab:matched-controls}
\fontsize{8}{10}\selectfont
\setlength{\tabcolsep}{2pt}
\renewcommand{\arraystretch}{1.1}
\begin{tabular}{@{}>{\raggedright\arraybackslash}m{0.16\linewidth} *{9}{>{\centering\arraybackslash}m{\dimexpr(\linewidth-0.16\linewidth-18\tabcolsep)/9\relax}}@{}}
\toprule
\textbf{Method} & \textbf{Retrieval} & \makecell{\textbf{Math}\\\textbf{Verse}} & \makecell{\textbf{MATH-}\\\textbf{Vision}} & \makecell{\textbf{Math}\\\textbf{Vista}} & \makecell{\textbf{We-}\\\textbf{Math}} & \makecell{\textbf{Hallusion}\\\textbf{Bench}} & \textbf{ChartQA} & \textbf{MMMU} & \textbf{Avg.} \\
\midrule
Cold-start & Off & 48.8 & 27.3 & 70.2 & 64.6 & 66.2 & 84.3 & 59.0 & 60.1 \\
No-skill GRPO & Off & 50.6 & 30.0 & 73.0 & 68.3 & 68.8 & 85.7 & 60.4 & 62.4 \\
Vision-SR1 & --- & 51.5 & 31.5 & 74.0 & 69.7 & 69.2 & 86.1 & 60.7 & 63.2 \\
Skill-$\pi$ & Off & 52.8 & 32.8 & 75.0 & 70.8 & 70.6 & 87.1 & 61.0 & 64.3 \\
Skill-$\pi$ & On & 54.2 & 34.5 & 76.3 & 72.8 & 71.7 & 87.8 & 61.4 & \textbf{65.5} \\
\bottomrule
\end{tabular}
\end{table}

\subsection{Alternative RL Training Algorithms}
\label{app:rl-algorithms}
We train Skill-$\pi$ with GRPO, DAPO, and GSPO using the same Qwen2.5-VL-7B-Instruct cold-start checkpoint, Vision-SR1-47K training data, answer-rollout budget, and evaluation protocol.
The skill construction, selection, utilization, and evolution workflow is shared across all three runs.
Table~\ref{tab:rl-algorithms} shows seven-benchmark averages of 65.5\%, 65.9\%, and 65.2\%, respectively, demonstrating consistent gains across these RL training algorithms.

\begin{table}[!htbp]
\centering
\setlength{\belowcaptionskip}{5pt}
\caption{Skill-$\pi$ trained with different RL algorithms (\%). The skill workflow is retained in every row.}
\label{tab:rl-algorithms}
\fontsize{8}{10}\selectfont
\setlength{\tabcolsep}{2pt}
\renewcommand{\arraystretch}{1.1}
\begin{tabular}{@{}>{\raggedright\arraybackslash}m{0.16\linewidth} *{8}{>{\centering\arraybackslash}m{\dimexpr(\linewidth-0.16\linewidth-16\tabcolsep)/8\relax}}@{}}
\toprule
\textbf{Algorithm} & \makecell{\textbf{Math}\\\textbf{Verse}} & \makecell{\textbf{MATH-}\\\textbf{Vision}} & \makecell{\textbf{Math}\\\textbf{Vista}} & \makecell{\textbf{We-}\\\textbf{Math}} & \makecell{\textbf{Hallusion}\\\textbf{Bench}} & \textbf{ChartQA} & \textbf{MMMU} & \textbf{Avg.} \\
\midrule
GRPO & 54.2 & 34.5 & 76.3 & 72.8 & 71.7 & 87.8 & 61.4 & 65.5 \\
DAPO & 54.6 & 35.3 & 76.8 & 73.1 & 72.1 & 88.0 & 61.7 & 65.9 \\
GSPO & 53.9 & 34.0 & 76.2 & 72.3 & 71.5 & 87.5 & 61.2 & 65.2 \\
\bottomrule
\end{tabular}
\end{table}

\subsection{Extended Training and Evolution}
\label{app:extended-training}
\subsubsection{Training to 300 Steps per Iteration}
We extend each of the three iterations to 300 training steps and report the seven-benchmark average every 20 steps in Table~\ref{tab:extended-steps}.
From step 100 to step 300, the average rises by 0.5 percentage points in iteration 1 and 0.4 points in iterations 2 and 3.
The gains gradually flatten within each iteration, with small fluctuations around the upward trend.

\begin{table}[!htbp]
\centering
\setlength{\belowcaptionskip}{5pt}
\caption{Extended within-iteration training of Qwen2.5-VL-7B-Instruct. Each entry is the seven-benchmark average score (\%).}
\label{tab:extended-steps}
\fontsize{8}{10}\selectfont
\setlength{\tabcolsep}{2pt}
\renewcommand{\arraystretch}{1.1}
\begin{tabular}{@{}*{4}{>{\centering\arraybackslash}m{\dimexpr(0.72\linewidth-6\tabcolsep)/4\relax}}@{}}
\toprule
\textbf{Training steps} & \textbf{Iteration 1} & \textbf{Iteration 2} & \textbf{Iteration 3} \\
\midrule
20 & 60.7 & 62.6 & 64.4 \\
40 & 61.2 & 63.0 & 64.8 \\
60 & 61.0 & 63.2 & 65.0 \\
80 & 61.8 & 63.6 & 65.1 \\
100 & 62.0 & 63.8 & 65.5 \\
120 & 62.2 & 63.7 & 65.6 \\
140 & 62.1 & 63.9 & 65.5 \\
160 & 62.3 & 64.0 & 65.7 \\
180 & 62.5 & 64.2 & 65.8 \\
200 & 62.4 & 64.1 & 65.8 \\
220 & 62.5 & 64.1 & 65.7 \\
240 & 62.5 & 64.3 & 65.9 \\
260 & 62.4 & 64.2 & 65.8 \\
280 & 62.6 & 64.3 & 65.9 \\
300 & 62.5 & 64.2 & 65.9 \\
\bottomrule
\end{tabular}
\end{table}

\subsubsection{Ten Evolution Rounds}
We extend evolution to ten rounds using the original per-round training and sampling schedule.
Table~\ref{tab:ten-rounds} reports benchmark scores and library updates after each round.
All rounds from 4 to 10 exceed the round-3 average of 65.5\%; performance peaks at 66.2\% in rounds 6 and 8 and reaches 66.0\% in round 10.
Over rounds 6--10, the library contains 1,071--1,084 entries as additions, merges, and removals continue.
``Merged'' records the net reduction in entry count due to merging.

\begin{table}[!htbp]
\centering
\setlength{\belowcaptionskip}{5pt}
\caption{Ten-round evolution of Qwen2.5-VL-7B-Instruct. Round 0 is the cold-start policy. Scores are percentages. Library counts are measured after consolidation.}
\label{tab:ten-rounds}
\fontsize{8}{10}\selectfont
\setlength{\tabcolsep}{2pt}
\renewcommand{\arraystretch}{1.1}
\begin{tabular}{@{}>{\raggedright\arraybackslash}m{0.17\linewidth} *{11}{>{\centering\arraybackslash}m{\dimexpr(\linewidth-0.17\linewidth-22\tabcolsep)/11\relax}}@{}}
\toprule
\textbf{Round} & \textbf{0} & \textbf{1} & \textbf{2} & \textbf{3} & \textbf{4} & \textbf{5} & \textbf{6} & \textbf{7} & \textbf{8} & \textbf{9} & \textbf{10} \\
\midrule
MathVerse & 48.8 & 50.7 & 52.5 & 54.2 & 54.6 & 54.3 & 55.0 & 54.8 & 55.2 & 54.7 & 55.0 \\
MATH-Vision & 27.3 & 29.8 & 32.2 & 34.5 & 35.0 & 35.2 & 35.5 & 35.1 & 35.7 & 35.3 & 35.6 \\
MathVista & 70.2 & 72.3 & 74.3 & 76.3 & 76.9 & 76.5 & 77.2 & 76.8 & 77.0 & 76.4 & 76.7 \\
We-Math & 64.6 & 67.5 & 70.2 & 72.8 & 73.3 & 72.9 & 73.7 & 73.1 & 73.6 & 72.8 & 73.3 \\
HallusionBench & 66.2 & 68.1 & 69.9 & 71.7 & 72.0 & 71.5 & 71.8 & 71.0 & 71.5 & 70.5 & 70.9 \\
ChartQA & 84.3 & 85.5 & 86.7 & 87.8 & 88.0 & 87.8 & 88.2 & 88.0 & 88.2 & 87.7 & 87.9 \\
MMMU & 59.0 & 59.9 & 60.7 & 61.4 & 61.7 & 61.8 & 62.1 & 62.3 & 62.0 & 62.4 & 62.6 \\
Avg. & 60.1 & 62.0 & 63.8 & 65.5 & 65.9 & 65.7 & 66.2 & 65.9 & 66.2 & 65.7 & 66.0 \\
\midrule
Library size & 837 & 946 & 928 & 1039 & 1066 & 1074 & 1071 & 1078 & 1072 & 1084 & 1077 \\
Added & --- & 148 & 62 & 157 & 75 & 57 & 44 & 49 & 35 & 52 & 34 \\
Merged & --- & 21 & 47 & 28 & 31 & 33 & 29 & 24 & 25 & 24 & 23 \\
Removed & --- & 18 & 33 & 18 & 17 & 16 & 18 & 18 & 16 & 16 & 18 \\
\bottomrule
\end{tabular}
\end{table}

\subsection{Separating Policy Learning and Library Evolution}
\label{app:policy-library}
Starting from the same initial policy and library, we independently enable or freeze policy and library updates while keeping the training-query stream and answer-rollout budget fixed.
A frozen library retains its entries and utilities and disables the evolution objective; policy updates optimize selection and utilization against this fixed library.
We evaluate each resulting checkpoint with retrieval off and on using its corresponding frozen library and identical answer-decoding settings.
Table~\ref{tab:policy-library} shows that updating only the library reaches 61.5\% with retrieval, updating only the policy reaches 64.2\%, and updating both reaches 65.5\%.
Joint updates also produce the strongest policy without retrieval, at 64.3\%.
These results show complementary contributions from policy learning and library evolution.

\begin{table}[!htbp]
\centering
\setlength{\belowcaptionskip}{5pt}
\caption{Policy/library update controls. Scores average seven benchmarks (\%). Retrieval gains use unrounded averages and are then rounded to one decimal place.}
\label{tab:policy-library}
\fontsize{8}{10}\selectfont
\setlength{\tabcolsep}{2pt}
\renewcommand{\arraystretch}{1.1}
\begin{tabular}{@{}*{6}{>{\centering\arraybackslash}m{\dimexpr(\linewidth-10\tabcolsep)/6\relax}}@{}}
\toprule
\textbf{Policy updates} & \textbf{Library updates} & \textbf{Retrieval off} & \textbf{Retrieval on} & \textbf{Gain} & \textbf{Library size} \\
\midrule
Frozen & Frozen & 60.1 & 60.9 & $+0.8$ & 837 \\
Frozen & Enabled & 60.1 & 61.5 & $+1.5$ & 1016 \\
Enabled & Frozen & 63.6 & 64.2 & $+0.6$ & 837 \\
Enabled & Enabled & 64.3 & 65.5 & $+1.2$ & 1039 \\
\bottomrule
\end{tabular}
\end{table}

\section{Skill Construction Details}
\label{app:skill-construction}

\subsection{Visual State.}
Skill-$\pi$ associates each sample with a discrete visual state
$v_i=(\mathrm{domain}_i,\mathrm{pattern}_i,\mathrm{operation}_i)$
to provide a coarse characterization of the conditions under which a reasoning skill may be applicable.
The visual state is inferred from the image--question pair by the shared MLLM using a fixed taxonomy.
It consists of three complementary attributes:

\begin{itemize}[leftmargin=10pt,labelindent=0pt,itemindent=0pt]
	\item \textbf{Visual Domain.}
	The visual content is categorized as
	\textit{mathematical}, \textit{chart/document}, \textit{medical}, or \textit{general}.
	The first three correspond to visual mathematics and diagrams,
	charts or document-style visual content,
	and medical or biomedical images, respectively,
	while \textit{general} covers the remaining visual content.
	
	\item \textbf{Task Pattern.}
	The question is categorized as
	\textit{identify}, \textit{classify}, \textit{compare},
	\textit{count}, \textit{measure}, or \textit{solve}.
	These labels respectively describe tasks that ask what is present,
	assign a category or property,
	compare visible entities or quantities,
	count visible instances,
	directly read or estimate a numerical value,
	or derive an answer through calculation, rules, theorems, or multistep inference.
	
	\item \textbf{Operation Type.}
	The required operation is categorized as either
	\textit{perception} or \textit{reasoning}.
	\textit{Perception} denotes tasks that can be resolved mainly by directly reading,
	detecting, recognizing, or extracting visual information,
	whereas \textit{reasoning} requires further transformation of the visual evidence
	through comparison, calculation, logical relations, rules, or multistep inference.
\end{itemize}

When multiple task patterns appear plausible, we apply a fixed precedence rule to obtain a unique canonical label.
\textit{Solve} is used when explicit calculation, a theorem, a rule, or multistep inference is required;
\textit{compare} is used when comparison itself resolves the task;
\textit{measure} is reserved for values that can be directly read or visually estimated,
whereas calculated values are categorized as \textit{solve};
\textit{count} is used when counting visible instances directly answers the question;
\textit{classify} is used for category or property assignment;
and \textit{identify} covers tasks asking what is present, where it is, or whether it exists.
The operation type is determined independently of the task pattern.
For example, a comparison can be categorized as \textit{perception}
when the relevant values are directly visible,
or as \textit{reasoning} when additional inference is required.

\begin{promptbox}{System Prompt: Visual State Assignment}
	Analyze the image and question and assign exactly one canonical label for each visual task attribute.
	
	Choose labels only from the allowed sets below. Do not create new labels or variants.
	
	\textbf{visual\_domain:}
	
	\quad mathematical: visual mathematics, geometry, equations, diagrams, or quantitative mathematical problems
	
	\quad chart\_document: charts, plots, tables, diagrams, forms, or document-style visual content
	
	\quad medical: medical images, clinical figures, pathology, radiology, or biomedical visual content
	
	\quad general: all other visual content
	
	\textbf{task\_pattern:}
	
	\quad identify: determine what visible entity, object, text, relation, or finding is present, or whether it exists
	
	\quad classify: assign a visible entity or scene to a category, property, condition, shape, color, or class
	
	\quad compare: compare two or more visible entities, quantities, or properties
	
	\quad count: determine the number of visible items
	
	\quad measure: directly read or estimate a numeric value from the visual content
	
	\quad solve: derive the answer through a theorem, formula, calculation, symbolic manipulation, or multistep inference
	
	\textbf{operation\_type:}
	
	\quad perception: the answer can be obtained mainly by directly reading, detecting, recognizing, or extracting information from the image
	
	\quad reasoning: the visual evidence must be transformed through comparison, calculation, a rule, theorem, logical relation, or multistep inference
	
	Return exactly three XML elements:
	\texttt{<visual\_domain> </visual\_domain>},
	\texttt{<task\_pattern> </task\_pattern>}, and
	\texttt{<operation\_type> </operation\_type>}.
\end{promptbox}

The visual state is used as a structural compatibility constraint during skill construction and retrieval.
Successful samples are first separated according to their visual states before semantic grouping,
and skill retrieval is restricted to structurally compatible skills before question-semantic matching.

\subsection{Group-Level Skill Construction.}
Given the verified successful trajectory pool $\mathcal{T}^{(0)}$, we construct skills through cross-sample abstraction rather than independently distilling one skill from each successful trajectory.
For each successful sample $x_i$, we first obtain its question embedding
$e_i=E_q(q_i)$ using the frozen text encoder $E_q$.
Samples are grouped only when they share the same visual state and are sufficiently similar in question semantics:
\begin{equation}
	v_i=v_{i'},
	\qquad
	\operatorname{cos}(e_i,e_{i'}) \geq \tau_{\mathrm{grp}},
	\label{eq:skill-grouping}
\end{equation}
This first-stage constraint ensures that skill induction is performed over problems with compatible visual structures and related reasoning requirements.
For each verified successful trajectory $\tau_{i,k}$ in a retained group,
the shared MLLM first extracts a transient local observation
\begin{equation}
	\ell_{i,k}
	=
	F_{\mathrm{local}}
	\left(
	x_i,\,
	v_i,\,
	\tau_{i,k}
	\right)
	=
	\left(
	b_{i,k},\,
	p_{i,k}
	\right),
	\label{eq:local-success-evidence}
\end{equation}
where $b_{i,k}$ denotes the reasoning behavior associated with the successful trajectory
and $p_{i,k}$ denotes its sample-independent transferable principle.
During this extraction, sample-specific entities, values, labels, answer choices,
and final answers are explicitly removed.
The resulting $\ell_{i,k}$ serves only as intermediate evidence and is not stored as a persistent skill.
For each group $\mathcal{G}_j$, local evidence from different samples is then jointly abstracted by the shared MLLM:
\begin{equation}
	(\delta_j,\rho_j)
	=
	F_{\mathrm{group}}
	\left(
	v_j,\,
	\{\ell_{i,k}\}_{i\in\mathcal{G}_j}
	\right),
	\qquad
	|\mathcal{U}(\mathcal{G}_j)| \geq m,
	\label{eq:group-skill-induction}
\end{equation}
where $\mathcal{U}(\mathcal{G}_j)$ denotes the set of unique samples represented in the group,
$\delta_j$ describes the transferable capability and its applicability,
and $\rho_j$ specifies the corresponding reasoning strategy.
If no sufficiently consistent reasoning behavior is supported across the group,
the induction process returns \texttt{<NO\_SKILL/>} and no skill is added to the library.
This group-level construction explicitly separates sample-level evidence extraction
from persistent skill induction.
Consequently, a successful trajectory alone cannot directly produce a skill;
a reasoning behavior must recur across multiple related samples before being retained
as reusable experience.

\begin{promptbox}{System Prompt: Local Success Evidence}
	You analyze one verified successful trajectory for a single visual reasoning problem.
	
	Your goal is NOT to solve the problem and NOT to create a Skill.
	Identify the reusable reasoning behavior that made the trajectory successful.
	Remove sample-specific entities, values, labels, answer choices, and final answers.
	Do not introduce facts, rules, or domain knowledge unsupported by the trajectory.
	
	Return exactly:
	
	\texttt{<successful\_behavior>}\\
	The key visual reasoning behavior that contributes to the successful trajectory.\\
	\texttt{</successful\_behavior>}
	
	\texttt{<transferable\_principle>}\\
	Express the useful behavior without sample-specific entities, values,
	answer choices, or final answers.\\
	\texttt{</transferable\_principle>}
	
	Output no additional text.
\end{promptbox}

\begin{promptbox}{System Prompt: Group-Level Skill Induction}
	You are given reasoning evidence from several DIFFERENT visual reasoning problems
	belonging to a similar problem family.
	
	The problems may involve mathematical reasoning, charts and documents,
	general visual reasoning, or medical visual reasoning.
	
	Each evidence item summarizes:
	\begin{itemize}[leftmargin=1.2em,itemsep=0pt,topsep=1pt]
		\item the behavior associated with one verified successful trajectory;
		\item a sample-level transferable principle.
	\end{itemize}
	
	Your task is to induce a SINGLE transferable Skill that captures a reasoning
	behavior shared across the different samples.
	
	The Skill must satisfy all of the following:
	\begin{enumerate}[leftmargin=1.4em,itemsep=0pt,topsep=1pt]
		\item be supported by successful evidence from different samples;
		\item remain useful when sample-specific objects, values, labels,
		answer choices, and final answers change;
		\item describe a reusable visual reasoning capability, not an individual solution;
		\item be specific enough to alter reasoning behavior;
		\item avoid generic advice such as ``analyze carefully'',
		``inspect the image'', or ``reason step by step'';
		\item introduce no facts, rules, or domain knowledge unsupported by the evidence.
	\end{enumerate}
	
	If no sufficiently consistent transferable behavior exists across the group,
	return exactly:
	
	\texttt{<NO\_SKILL/>}
	
	Otherwise return exactly:
	
	\texttt{<description>}\\
	Describe what capability the Skill provides and under what observable
	conditions it is applicable.\\
	\texttt{</description>}
	
	\texttt{<strategy>}\\
	Give a concise ordered procedure for applying the Skill.\\
	\texttt{</strategy>}
	
	Output no additional text.
\end{promptbox}

\subsection{Skill Selection and Utilization Details}
\label{app:skill-utilization}

\paragraph{Skill Retrieval.}
Given a training sample $x_i=(I_i,q_i)$ with visual state $v_i$, we first restrict
the current skill library $\mathcal{S}^{(t)}$ to structurally compatible skills:
\begin{equation}
	\mathcal{C}_i^{(t)}
	=
	\left\{
	s_j\in\mathcal{S}^{(t)}
	\mid
	v_j=v_i
	\right\}.
	\label{eq:app-compatible-skills}
\end{equation}
The shared MLLM then generates a concise retrieval query $z_i$ describing the visual
reasoning capability required by the current problem without solving it.
Using a frozen text encoder $E(\cdot)$, we retrieve the candidate set
\begin{equation}
	\mathcal{B}_i^{(t)}
	=
	\operatorname{Top}_{L,s_j\in\mathcal{C}_i^{(t)}}
	\operatorname{cos}
	\left(
	E(z_i), E(\delta_j)
	\right),
	\label{eq:app-skill-retrieval}
\end{equation}
where $\delta_j$ is the description of skill $s_j$.
We retain the top-$L$ candidates with $L=5$ in all experiments.
The visual-state constraint is applied before semantic retrieval so that
question-level similarity alone cannot introduce structurally incompatible skills.

\begin{promptbox}{System Prompt: Retrieval Query Generation}
	Summarize the visual reasoning capability required by the image and question for retrieval.
	Describe what needs to be recognized or reasoned about and the operation required,
	without solving the problem or including the answer.
	Return only one concise retrieval query.
\end{promptbox}

\paragraph{Skill Selection.}
Rather than directly using the highest-similarity retrieved skill,
Skill-$\pi$ lets the shared policy judge its actual applicability to the current
image--question pair.
At decision $k$, let $\mathcal B_{i,k}^{(t)}$ be the retrieved set
with previously selected skill IDs removed. The policy samples $K$ decisions:
\begin{equation}
	d_{i,k}
	\sim
	\pi_{\theta}^{(t)}
	\left(
	\cdot
	\mid
	x_i,
	v_i,
	\mathcal{B}_{i,k}^{(t)}
	\right),
	\qquad k=1,\ldots,K,
	\label{eq:app-skill-selection}
\end{equation}
where each decision $d_{i,k}$ contains a ranking over the remaining candidates
and either selects the highest-ranked applicable skill
$s_{i,k}^{*}$ or rejects all candidates.
Previously selected skill IDs are excluded from subsequent selections for the same query.
A rejected selection is represented as $s_{i,k}^{*}=\varnothing$ and defines
an unguided reasoning branch.

This policy-based selection provides a second applicability check beyond embedding
similarity.
In particular, the policy considers whether the candidate skill matches the current
visual configuration, required givens, and reasoning operation, rather than treating
semantic similarity as sufficient evidence of applicability.

\begin{promptbox}{System Prompt: Skill Selection}
	Rank the candidate Skill cards for the current image and question.
	
	Treat every Skill as optional advice, not ground truth.
	Semantic similarity alone is not enough: a Skill's visual configuration,
	required givens, and reasoning operation must match the current problem.
	Use the image, question, and initial visual state when comparing Skills.
	Do not solve the question.
	
	Return exactly one JSON object with this schema:
	
	\texttt{\{"ranking": ["skill\_id", "..."],}\\
	\texttt{"selected\_skill\_id": "skill\_id or null"\}}
	
	Rules:
	\begin{itemize}[leftmargin=1.2em,itemsep=0pt,topsep=1pt]
		\item \texttt{ranking} must contain every provided \texttt{skill\_id}
		exactly once, ordered from most to least useful;
		\item \texttt{selected\_skill\_id} must equal the first ranked ID only
		when it is genuinely applicable;
		\item if none is genuinely applicable,
		\texttt{selected\_skill\_id} must be \texttt{null};
		\item output no other keys or text.
	\end{itemize}
\end{promptbox}

\paragraph{Skill Utilization.}
Each selection decision defines an independent reasoning branch.
For a selected skill $s_{i,k}^{*}$, we provide only its description
$\delta_{i,k}^{*}$ and strategy $\rho_{i,k}^{*}$ as optional guidance,
and sample $G$ reasoning trajectories:
\begin{equation}
	\tau_{i,k,g}
	\sim
	\pi_{\theta}^{(t)}
	\left(
	\cdot
	\mid
	x_i,
	v_i,
	s_{i,k}^{*}
	\right),
	\qquad g=1,\ldots,G.
	\label{eq:app-skill-utilization}
\end{equation}
If $s_{i,k}^{*}=\varnothing$, the same policy instead solves the problem directly
without external skill guidance.
Each trajectory is evaluated using the task verifier,
\begin{equation}
	r_{i,k,g}
	=
	\mathcal{V}
	\left(
	\operatorname{Ans}(\tau_{i,k,g}),
	a_i
	\right),
	\label{eq:app-task-reward}
\end{equation}
where $r_{i,k,g}\in\{0,1\}$ denotes answer correctness.

\begin{promptbox}{System Prompt: Skill Utilization}
	When a selected Skill is provided, treat it as optional advice rather than ground truth.
	Check it against the image and question, and ignore it when it conflicts with visible evidence.
	Do not mention or discuss the Skill in the response.
	
	When the selected Skill is null, solve directly from the image, question,
	and options when provided.
\end{promptbox}

Importantly, a selected skill is treated only as optional reasoning guidance.
The policy is explicitly instructed to check the skill against the visual evidence
and ignore it when the suggested strategy conflicts with the current problem.
This design reduces negative transfer from imperfect or only partially applicable skills.

\paragraph{Branch Structure.}
We distinguish three quantities in skill-guided interaction.
The retrieval stage retains five candidate skills in
$\mathcal{B}_i^{(t)}$;
the policy then samples $K$ skill-selection decisions conditioned on this same
candidate set;
and each resulting selection branch generates $G$ utilization trajectories.
Therefore, the candidate-set size controls retrieval coverage,
$K$ controls exploration over alternative skill choices,
and $G$ controls stochastic exploration under a fixed skill-conditioned branch.

\subsection{Skill Evolution Details}
\label{app:skill-evolution}

\paragraph{Experience Reflection.}
Skill evolution starts from the verified interaction experience generated during
skill-guided exploration.
For each task $x_i$, we collect the outcomes of all selection branches and
their corresponding utilization rollouts as
\begin{equation}
	\mathcal{O}_i
	=
	\left\{
	\left(
	s_{i,k}^{*},
	\tau_{i,k,g},
	r_{i,k,g}
	\right)
	\right\}_{k=1,g=1}^{K,G}.
	\label{eq:evolution-outcomes}
\end{equation}
Successful trajectories are first summarized into local reusable evidence using
the same abstraction principle adopted during initial skill construction.
These trajectory-level observations capture the successful reasoning behavior
without directly modifying the persistent skill library.

The shared policy then reflects over the complete set $\mathcal{O}_i$ to compare
alternative skill selections, successful reasoning patterns, remaining failure
modes, and uncovered skill gaps.
We denote this task-level evolution proposal as
\begin{equation}
	\tilde{s}_i
	=
	F_{\mathrm{evo}}
	\left(
	x_i,\,
	v_i,\,
	\mathcal{O}_i
	\right),
	\label{eq:evolution-proposal}
\end{equation}
where $\tilde{s}_i$ summarizes whether the observed experience supports
reinforcing an existing reasoning behavior, revising an incomplete strategy,
or expanding the library with a previously uncovered capability.
The proposal itself is transient and does not immediately modify the skill library.
Failed trajectories are used only to identify limitations and skill gaps and are
never treated as successful evidence.

\begin{promptbox}{System Prompt: Skill Evolution Reflection}
	Reflect on the complete group of verified attempts for one task.
	Compare skill selections, successful reasoning patterns, remaining failure modes
	and skill gaps.
	Decide whether to reinforce, revise or expand a reusable skill.
	Do not treat failed behavior as a success.
	
	Return exactly
	\texttt{<successful\_behavior>...</successful\_behavior>}
	followed by
	\texttt{<transferable\_principle>...</transferable\_principle>}.
	
	Use the second field for the transferable principle, limitations,
	skill gap and proposed revision.
	If none succeeded, state that explicitly; do not invent successful evidence.
	This is a proposal only.
\end{promptbox}

\paragraph{Utility Update and Delayed Credit.}
One utility update corresponds to one subsequent query on which a constructed
skill is used. Its $G=8$ rollout outcomes are averaged before updating the EMA:
\begin{equation}
 \bar r_j^{(\ell)}=\frac{1}{G}\sum_{g=1}^G r_{j,\ell,g},\qquad
 u_j^{(\ell)}=(1-\alpha)u_j^{(\ell-1)}+\alpha\bar r_j^{(\ell)},
 \quad u_j^{(0)}=u_0.
 \label{eq:app-utility-update}
\end{equation}
Here $\ell$ counts skill--query reuse interactions, not individual trajectories;
\texttt{num\_uses} increases once per such interaction. We use $u_0=0.5$ and
$\alpha=0.10$. Source-task rewards determine successful construction evidence,
whereas subsequent-query branch means determine utility.

Let $j(i)$ map a stored task-level proposal to the skill constructed from its
group. The target $\hat u_i=u_{j(i)}$ is shared by all proposals contributing to
that skill. At an update, $\mathcal H$ contains proposals linked to constructed
skills with reuse feedback collected after their construction or integration,
drawn across different construction
groups. Proposal indices identify stored task--round records. We normalize
their targets as
\begin{equation}
 A_i^{\mathrm{evo}}=\frac{\hat u_i-\mu_{\mathcal H}^{\mathrm{evo}}}
 {\sigma_{\mathcal H}^{\mathrm{evo}}+\eta},\quad
 \mu_{\mathcal H}^{\mathrm{evo}}=\frac{1}{|\mathcal H|}\sum_{i\in\mathcal H}\hat u_i,
 \quad (\sigma_{\mathcal H}^{\mathrm{evo}})^2=
 \frac{1}{|\mathcal H|}\sum_{i\in\mathcal H}(\hat u_i-\mu_{\mathcal H}^{\mathrm{evo}})^2.
 \label{eq:app-evolution-advantage}
\end{equation}
This compares task-group proposals across construction groups, rather than
comparing trajectories within one task. Proposals awaiting sufficient support
or subsequent feedback are retained without an evolution update. Equal target
utilities yield zero relative credit.

\paragraph{Skill Library Consolidation.}
The persistent proposal buffer accumulates task-level records with at least
one successful source rollout:
\begin{equation}
 \mathcal E^{(t)}=\{(x_i,\mathcal O_i,\tilde s_i)\mid
 \operatorname{Success}(\mathcal O_i)=1\},\quad
 \operatorname{Success}(\mathcal O_i)=\mathbb I[\max_{k,g}r_{i,k,g}=1].
 \label{eq:app-evolution-buffer}
\end{equation}
Records are grouped by visual state and question similarity. A group is
processed once it contains at least $m$ unique samples: the same group-level
skill-construction procedure extracts recurring successful evidence and either
returns a reusable skill or \texttt{<NO\_SKILL/>}. A constructed skill is added
to the library or integrated with a compatible entry; its source proposal
links are retained through refinement or merging. Insufficient-support groups
remain buffered. Thus, no prior reuse utility is required to construct a new
skill. The resulting library update is
\begin{equation}
 \mathcal S^{(t+1)}=\operatorname{Consolidate}(\mathcal S^{(t)},\mathcal E^{(t)}).
 \label{eq:app-library-consolidation}
\end{equation}
Once the skill is reused on subsequent queries, its utility supplies the
target for all associated proposal-generation records. We retain each
record's generated tokens and behavior-policy log probabilities for its later
stage-masked update.

\paragraph{Evolution Configuration.}
The grouping, minimum-support, refinement, and utility-update settings are
summarized in Table~\ref{tab:training-hyperparameters}.
Skill evolution reuses the grouping and minimum-support constraints of initial
construction, while the refinement similarity threshold governs updates to
compatible existing skills.

\section{Algorithm Details}
\label{app:algorithm}

\paragraph{Overall Algorithm.}
Algorithm~\ref{alg:skillpi} summarizes the $T$ evolution rounds of Skill-$\pi$.
Starting from the current policy and persistent skill library, the policy first
performs skill-guided interaction and one reflection per task group. Buffered proposals
undergo cross-sample skill construction; subsequent skill reuse returns
credit to their source reflections for stage-specific policy optimization.

\begin{algorithm}[t]
 \caption{Skill--Policy Co-Evolution in Skill-$\pi$}
 \label{alg:skillpi}
 \small
 \begin{algorithmic}[1]
 \Require Training data $\mathcal D$, policy $\pi_\theta^{(0)}$, library $\mathcal S^{(0)}$, rounds $T$
 \Ensure Policy $\pi_\theta^{(T)}$ and library $\mathcal S^{(T)}$
 \State Initialize persistent proposal buffer and proposal-to-skill links
 \For{$t=0,\ldots,T-1$}
 \algstage{Group-Level Interaction and Reflection}
 \For{each $(x_i,a_i)\in\mathcal D$, where $x_i=(I_i,q_i)$}
 \State Infer $v_i$ and retrieve $L=5$ candidate skills
 \State Select $K=2$ distinct skills to form utilization branches
 \For{$k=1,\ldots,K$}
 \State Sample $G=8$ trajectories $\{\tau_{i,k,g}\}_g$ and verify $\{r_{i,k,g}\}_g$
 \State Update the reused skill's utility once using $\bar r_{i,k}=G^{-1}\sum_g r_{i,k,g}$
 \EndFor
 \State Collect all $KG$ outcomes as $\mathcal O_i$; generate one proposal $\tilde s_i$
 \State Store proposal tokens and their behavior-policy log probabilities
 \State Add successfully supported $(x_i,\mathcal O_i,\tilde s_i)$ to the proposal buffer
 \EndFor
 \algstage{Skill Construction and Delayed Feedback}
 \State Group buffered proposals by visual state and question similarity
 \For{each group with at least $m$ unique samples}
 \State Apply group-level skill construction; integrate a valid skill into the library
 \State Link all contributing proposals to the constructed or integrated skill
 \EndFor
 \State Retain insufficient-support groups; obtain $\mathcal S^{(t+1)}$
 \State Form $\mathcal H$ from linked proposals with subsequent reuse feedback
 \algstage{Stage-Specific Policy Optimization}
 \State Compute $A_{i,k,g}^{\mathrm{util}}$ within branches and $A_{i,k}^{\mathrm{sel}}$ across branches
 \State If $\mathcal H\ne\varnothing$, compute $A_i^{\mathrm{evo}}$ using the linked skill utilities
 \State Optimize the masked joint objective to obtain $\pi_\theta^{(t+1)}$
 \EndFor
 \State \Return $\pi_\theta^{(T)},\mathcal S^{(T)}$
 \end{algorithmic}
\end{algorithm}

\subsection{From GRPO to Stage-Specific Credit Assignment}
\label{app:stage-credit-derivation}

\paragraph{Standard group-relative credit.}
Outcome-supervised GRPO~\citep{deepseekmath} compares responses to the same
query and broadcasts each response's normalized reward to its generated tokens.
For the $KG$ skill-conditioned trajectories of sample $i$, a flat version uses
\begin{equation}
	\mu_i=\frac{1}{KG}\sum_{k,g}r_{i,k,g},\qquad
	(\sigma_i^{\mathrm{flat}})^2=\frac{1}{KG}\sum_{k,g}(r_{i,k,g}-\mu_i)^2,
	\qquad A_{i,k,g}^{\mathrm{flat}}=
	\frac{r_{i,k,g}-\mu_i}{\sigma_i^{\mathrm{flat}}+\eta}.
	\label{eq:app-flat-credit}
\end{equation}
Here $\eta>0$ is the numerical stabilizer and $\epsilon$ is the clipping
radius, following the main-text notation. A flat group mixes variation in the selected skill with variation
in its execution. We retain GRPO's clipped surrogate but change the comparison
groups and the tokens receiving each credit signal.

\paragraph{Separating selection from utilization.}
Fix a query and candidate library, and suppress the sample index temporarily.
Let $d$ be the generated selection decision, $s(d)$ its selected skill, and
$\tau$ a utilization trajectory. The shared policy factorizes as
$p_\theta(d,\tau)=\pi_\theta(d\mid x)\pi_\theta(\tau\mid x,s(d))$,
where fixed stage prompts and retrieved candidates are implicit.
Define $Q_\theta(d)=\mathbb{E}[r\mid d]$ and
$V_\theta=\mathbb{E}_d[Q_\theta(d)]$. The score-function identity gives
\begin{align}
	\nabla_\theta\mathbb{E}[r]
	&=\mathbb{E}\!\left[r\nabla_\theta\log\pi_\theta(d\mid x)
	+r\nabla_\theta\log\pi_\theta(\tau\mid x,s(d))\right] \notag\\
	&=\mathbb{E}\!\left[(Q_\theta(d)-V_\theta)
	\nabla_\theta\log\pi_\theta(d\mid x)
	+(r-Q_\theta(d))\nabla_\theta\log\pi_\theta(\tau\mid x,s(d))\right].
	\label{eq:app-hierarchical-gradient}
\end{align}
The second equality follows from conditional expectation and the zero mean
of each conditional policy score. Thus selection receives the expected value
of its branch, whereas utilization receives the residual relative to that branch.
This identity holds for the population, unnormalized task-reward gradient;
sample-based normalization and clipping below define a surrogate update.

The quantities $\mu_i$ and $\bar r_{i,k}$ below equal the main-text
$\mu_i^{\mathrm{sel}}$ and $\mu_{i,k}$, respectively.
Under the rollout policy, estimate $Q(d_k)$ by
$\bar r_{i,k}=G^{-1}\sum_g r_{i,k,g}$ and $V$ by
$\mu_i=K^{-1}\sum_k\bar r_{i,k}$. Every sampled centered reward then decomposes
\emph{exactly} into two terms:
\begin{equation}
	r_{i,k,g}-\mu_i
	=\underbrace{\bar r_{i,k}-\mu_i}_{\text{between-branch selection credit}}
	+\underbrace{r_{i,k,g}-\bar r_{i,k}}_{\text{within-branch utilization credit}}.
	\label{eq:app-credit-decomposition}
\end{equation}
The within-branch residual sums to zero over $g$, so it cancels when credit
is averaged for a selection decision. With population-form empirical standard
deviations, the same structure yields
\begin{equation}
	\begin{aligned}
		(\sigma_i^{\mathrm{flat}})^2
		&=(\sigma_i^{\mathrm{sel}})^2+\frac{1}{K}\sum_k\sigma_{i,k}^2,\\
		(\sigma_i^{\mathrm{sel}})^2&=\frac{1}{K}\sum_k(\bar r_{i,k}-\mu_i)^2,
		\qquad \sigma_{i,k}^2=\frac{1}{G}\sum_g(r_{i,k,g}-\bar r_{i,k})^2.
	\end{aligned}
	\label{eq:app-credit-variance}
\end{equation}
Normalizing each component by its own comparison group gives the main-text
selection and utilization advantages:
\begin{equation}
	A_{i,k}^{\mathrm{sel}}=\frac{\bar r_{i,k}-\mu_i}{\sigma_i^{\mathrm{sel}}+\eta},
	\qquad
	A_{i,k,g}^{\mathrm{util}}=\frac{r_{i,k,g}-\bar r_{i,k}}{\sigma_{i,k}+\eta}.
	\label{eq:app-stage-normalization}
\end{equation}
In particular, flat credit can be reconstructed as
\begin{equation}
	A_{i,k,g}^{\mathrm{flat}}
	=\frac{\sigma_i^{\mathrm{sel}}+\eta}{\sigma_i^{\mathrm{flat}}+\eta}
	A_{i,k}^{\mathrm{sel}}
	+\frac{\sigma_{i,k}+\eta}{\sigma_i^{\mathrm{flat}}+\eta}
	A_{i,k,g}^{\mathrm{util}}.
	\label{eq:app-flat-stage-relation}
\end{equation}
Our method routes these components to different decisions and normalizes them
separately, rather than broadcasting their sum. It is therefore a structured
extension of GRPO, not an algebraically identical objective. Finite-group
centering and scaling need not give an unbiased estimator of
Eq.~\ref{eq:app-hierarchical-gradient}; a constant-reward group has zero advantage.

\paragraph{Why group-level evolution needs credit.}
One proposal $e_i=\tilde s_i$ is sampled after the complete outcome group
$\mathcal O_i$ has been observed. Conditional on its history $h_i$, any source
score $R(\mathcal O_i)$ is fixed. Consequently,
\begin{equation}
 \mathbb E_{e_i\mid h_i}[R(\mathcal O_i)\nabla_\theta\log\pi_\theta(e_i\mid h_i)]
 =R(\mathcal O_i)\nabla_\theta\sum_{e_i}\pi_\theta(e_i\mid h_i)=0.
 \label{eq:app-evolution-causality}
\end{equation}
Thus the observed group score cannot distinguish alternative reflections on
that same group. A proposal instead receives credit after its cross-sample
construction group produces a skill and that skill is reused. For skill $j$,
the per-query EMA expands to
\begin{equation}
 u_j^{(n)}=(1-\alpha)^nu_0+
 \alpha\sum_{\ell=1}^{n}(1-\alpha)^{n-\ell}\bar r_j^{(\ell)},
 \qquad \bar r_j^{(\ell)}=\frac1G\sum_g r_{j,\ell,g}.
 \label{eq:app-delayed-evolution-credit}
\end{equation}
The utility $u_{j(i)}$ is returned to every contributing proposal $i$.
Normalizing $\hat u_i=u_{j(i)}$ across the feedback-bearing proposal batch
$\mathcal H$ yields Eq.~\ref{eq:evolution_advantage}. Proposals linked to the
same skill share a target, so this is group-level transfer credit, not an
estimate of each proposal's isolated contribution. Unlike the within-query
selection and utilization groups, $\mathcal H$ spans different construction
groups. This utility term extends the task-reward objective.

\paragraph{Recovering the stage-masked objective.}
Let $\ell_\epsilon(\rho,A)=\min\{\rho A,
\operatorname{clip}(\rho,1-\epsilon,1+\epsilon)A\}$. For a stored decision
record $b$ at stage $c$, define
\begin{equation}
 L_b^c(\theta)=\frac1{|\mathcal M_b^c|}\sum_{m\in\mathcal M_b^c}
 \ell_\epsilon\!\left(
 \frac{\pi_\theta(y_{b,m}\mid h_{b,m})}
 {\pi_{\mathrm{beh},b}(y_{b,m}\mid h_{b,m})},A_b^c\right).
 \label{eq:app-stage-surrogate}
\end{equation}
Here $\pi_{\mathrm{beh},b}$ is the policy that generated that record; its token
probabilities are retained for updates. Rewards, utilities, and
advantages are fixed targets during optimization. Selection records are
indexed by $(i,k)$, utilization records by $(i,k,g)$, and evolution records
by the task-group proposal index $i$. Their weighted averages give
\begin{equation}
 \begin{aligned}
 \mathcal J(\theta)
 &=\mathbb E_i\!\left[\frac1{KG}\sum_{k,g}L_{i,k,g}^{\mathrm{util}}
 +\frac{\lambda_{\mathrm{sel}}}{K}\sum_k L_{i,k}^{\mathrm{sel}}\right]\\
 &\quad+\lambda_{\mathrm{evo}}\mathbb E_{\mathcal H}\!\left[
 \frac1{|\mathcal H|}\sum_{i\in\mathcal H}L_i^{\mathrm{evo}}\right]
 -\beta D_{\mathrm{KL}}(\pi_\theta\Vert\pi_{\mathrm{ref}}).
 \end{aligned}
 \label{eq:app-derived-objective}
\end{equation}
This recovers Eq.~\ref{eq:joint_objective} with the appropriate sampling units:
one credit per selection, one per utilization trajectory, and one per task-group
reflection. Each credit is applied only to its stage's tokens. The evolution
term is omitted when no eligible feedback-bearing batch is available.

\clearpage

\section{Case Studies}

\label{app:case-studies}

\noindent We present three qualitative case studies from the medical, mathematical, and chart--document domains to illustrate how retrieved skills improve multimodal reasoning. Each case provides the original image and question, the retrieved candidate skills and selected skill, and a comparison between the skill-assisted and base-model responses. These examples highlight how reusable skills help the model better translate perceived evidence into consistent decisions, appropriate geometric relations, and task-relevant reasoning operations.

\subsection{Case 1: Medical anatomy}

\label{app:case-medical}

\begin{casestudybox}{CaseNeutral}{Case 1 | Medical anatomy}

\caseheading{CaseNeutral}{Original image}

{\centering\includegraphics[width=0.90\linewidth,height=0.30\textheight,keepaspectratio]{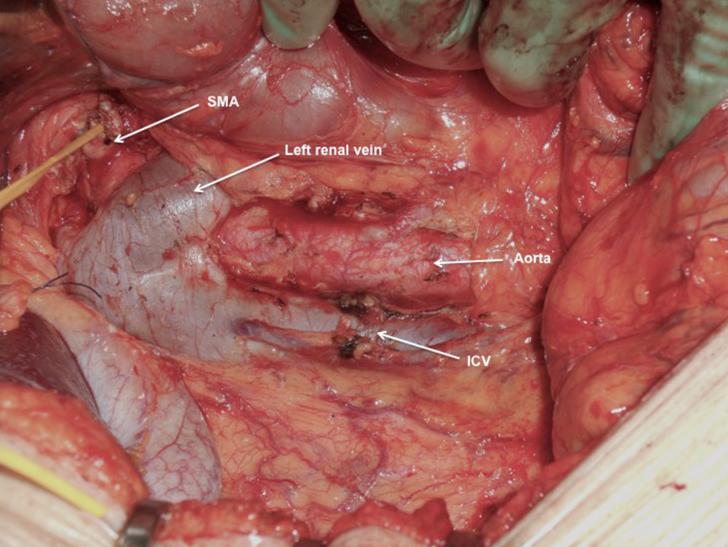}\par}

\casefile{CaseNeutral}{Complete question and reference answer}{case_studies/medical_question.txt}

\casefile{CaseBlue}{Retrieval query}{case_studies/medical_query.txt}

\casefile{CaseNeutral}{Candidate 1/5: s\_254fe316ed6216c2}{case_studies/medical_candidate_1.txt}

\casefile{CaseNeutral}{Candidate 2/5: s\_f598a60fda9d296a}{case_studies/medical_candidate_2.txt}

\casefile{CaseNeutral}{Candidate 3/5: s\_cf9dced55d97773e}{case_studies/medical_candidate_3.txt}

\casefile{CaseNeutral}{Candidate 4/5: s\_7015b874590183c7}{case_studies/medical_candidate_4.txt}

\casefile{CaseNeutral}{Candidate 5/5: s\_051b7f16b4c37ce4}{case_studies/medical_candidate_5.txt}

\casefile{CaseBlue}{Reranking output (verbatim)}{case_studies/medical_ranking.display.txt}
\casefile{CaseBlue}{Selected skill (complete)}{case_studies/medical_selected.display.txt}

\casefullfile{CaseGreen}{Skill-assisted response: correct (complete)}{case_studies/medical_assisted.txt}

\casefullfile{CaseRed}{Base-model response: incorrect (complete)}{case_studies/medical_base.txt}

\caseheading{CaseNeutral}{Reading the contrast}

The contrast highlights the benefit of an explicit anatomical-localization skill. Although the base model recognizes that the SMA lies above the left renal vein, it fails to preserve this visual evidence when producing the final answer, resulting in a contradictory choice. In contrast, the selected skill structures the reasoning around locating the relevant anatomical structures, interpreting their spatial relationship, and grounding the decision in that relation. This leads to a consistent evidence-to-answer mapping and the correct choice, illustrating how reusable skills can stabilize multimodal reasoning beyond merely recognizing the right visual cues.

\end{casestudybox}

\clearpage

\subsection{Case 2: Geometry}

\label{app:case-math}

\begin{casestudybox}{CaseNeutral}{Case 2 | Geometry}

\caseheading{CaseNeutral}{Original image}

{\centering\includegraphics[width=0.90\linewidth,height=0.22\textheight,keepaspectratio]{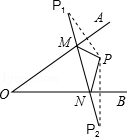}\par}

\casefile{CaseNeutral}{Complete question and reference answer}{case_studies/math_question.display.txt}

\casefile{CaseBlue}{Retrieval query}{case_studies/math_query.txt}

\casefile{CaseNeutral}{Candidate 1/5: s\_92ffeedb49ae02d3}{case_studies/math_candidate_1.txt}

\casefile{CaseNeutral}{Candidate 2/5: s\_a99cee5ff9b7367f}{case_studies/math_candidate_2.txt}

\casefile{CaseNeutral}{Candidate 3/5: s\_ad58a12f1efcc326}{case_studies/math_candidate_3.txt}

\casefile{CaseNeutral}{Candidate 4/5: s\_5aeb5793ae8a10c5}{case_studies/math_candidate_4.txt}

\casefile{CaseNeutral}{Candidate 5/5: s\_d2cea4e5bc7add58}{case_studies/math_candidate_5.txt}

\casefile{CaseBlue}{Reranking output}{case_studies/math_ranking.display.txt}
\casefile{CaseBlue}{Selected skill (complete)}{case_studies/math_selected.display.txt}

\casefullfile{CaseGreen}{Skill-assisted response: correct (complete)}{case_studies/math_assisted.display.txt}

\casefullfile{CaseRed}{Base-model response: incorrect (complete)}{case_studies/math_base.display.txt}

\caseheading{CaseNeutral}{Reading the contrast}

The contrast shows how the retrieved geometric skill turns reflection symmetry into the correct equal-length constraints. The base model recognizes the symmetric configuration but incorrectly interprets it as implying that the target perimeter should be half of \(P_1P_2\), leading to \(3\) cm. With the skill, the model instead uses the reflection-induced relations \(PM=P_1M\) and \(PN=P_2N\), allowing the triangle perimeter to be rewritten along the collinear segment \(P_1P_2\) and yielding the correct \(6\) cm. This illustrates how a reusable geometric skill can convert a recognized visual relation into the appropriate reasoning operation rather than an unsupported heuristic.

\end{casestudybox}

\clearpage

\subsection{Case 3: Table reasoning}

\label{app:case-chart}

\begin{casestudybox}{CaseNeutral}{Case 3 | Table reasoning}

\caseheading{CaseNeutral}{Original image}

{\centering\includegraphics[width=0.90\linewidth,height=0.30\textheight,keepaspectratio]{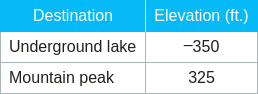}\par}

\casefile{CaseNeutral}{Complete question and reference answer}{case_studies/chart_question.txt}

\casefile{CaseBlue}{Retrieval query}{case_studies/chart_query.txt}

\casefile{CaseNeutral}{Candidate 1/5: s\_31bed783874c756f}{case_studies/chart_candidate_1.txt}

\casefile{CaseNeutral}{Candidate 2/5: s\_2788daa8385a93a9}{case_studies/chart_candidate_2.txt}

\casefile{CaseNeutral}{Candidate 3/5: s\_1e445ee496ffe54d}{case_studies/chart_candidate_3.txt}

\casefile{CaseNeutral}{Candidate 4/5: s\_817ea85dbcdad0ae}{case_studies/chart_candidate_4.txt}

\casefile{CaseNeutral}{Candidate 5/5: s\_a9fb2c4e4c9b0fef}{case_studies/chart_candidate_5.txt}

\casefile{CaseBlue}{Reranking output}{case_studies/chart_ranking.display.txt}
\casefile{CaseBlue}{Selected skill (complete)}{case_studies/chart_selected.display.txt}

\casefullfile{CaseGreen}{Skill-assisted response: correct (complete)}{case_studies/chart_assisted.txt}

\casefullfile{CaseRed}{Base-model response: incorrect (complete)}{case_studies/chart_base.txt}

\caseheading{CaseNeutral}{Reading the contrast}

The contrast directly shows the benefit of the retrieved comparison skill. Both responses correctly identify the elevations as \(-350\) ft and \(325\) ft, but the base model incorrectly treats positive elevation as being farther from sea level. The selected skill instead specifies the appropriate operation: compare the absolute distances from the reference level. Following this strategy, the skill-assisted model explicitly computes \(350>325\) and correctly selects the underground lake. This case illustrates how a reusable skill can supply the missing reasoning operation even when the underlying visual quantities have already been correctly perceived.

\end{casestudybox}

\section{Limitations and Future Work}
\label{app:limitations}

Our evaluation focuses on multimodal reasoning tasks with verifiable answers
and does not systematically distinguish failures of reasoning strategy from
perceptual errors or missing world knowledge. Skill transfer primarily targets
cases where the model can access the necessary evidence and knowledge but
struggles to select or execute an appropriate reasoning strategy.
It cannot be assumed to recover visual information the model cannot perceive
or supply knowledge absent from both the policy and the skill library.
Evaluating recovery separately across these failure modes and extending
verification beyond answer correctness remain important directions for future work.

The fixed visual-state taxonomy and exact-match filtering may restrict reuse
across categories and limit skill composition for tasks requiring multiple
reasoning operations. Our evaluation also covers only a finite number of
self-improvement rounds, leaving long-term stability and scalability untested.
As the library grows, retrieval costs, redundant skills, and accumulated errors
may affect continued improvement. Adaptive skill organization, explicit skill
composition, and longer-horizon evaluations are needed to assess these risks.
Extending the framework to open-ended tasks will additionally require reliable
feedback beyond the verifiable-answer setting studied here.

\end{document}